%% file: main.tex
\pdfoutput=1
\documentclass[11pt]{article}

\usepackage[margin=1in]{geometry}
\usepackage[T1]{fontenc}
\usepackage[utf8]{inputenc}
\usepackage{lmodern}
\usepackage{microtype}
\usepackage{amsmath,amssymb}
\usepackage{booktabs}
\usepackage{tabularx}
\usepackage{array}
\usepackage{graphicx}
\usepackage{xcolor}
\usepackage[shortlabels]{enumitem}
\usepackage{tikz}
\usepackage[section]{placeins}   
\usepackage{float}                
\usepackage{caption}
\usetikzlibrary{positioning,arrows.meta,calc}
\usepackage{pgfplots}
\pgfplotsset{compat=1.18}
\usepackage[numbers,sort&compress]{natbib}
\usepackage[colorlinks=true,linkcolor=blue!50!black,citecolor=blue!50!black,urlcolor=blue!50!black]{hyperref}
\usepackage[capitalise,noabbrev]{cleveref}

\newcommand{\sys}{\textmd{\textsc{Assay}}}   
\newcommand{\ck}{CompoundingKernel}   
\newcommand{\lsp}{Lightspeed}         
\newcommand{\solx}{SOL-ExecBench}
\newcommand{\code}[1]{\texttt{#1}}

\newcolumntype{L}{>{\raggedright\arraybackslash}X}
\newcolumntype{P}[1]{>{\raggedright\arraybackslash}p{#1}}
\setlist{itemsep=2pt,topsep=4pt}

\title{\sys{}: Agents Propose, Code Disposes\\[2pt]
{\Large Gate-Guarded Autonomous Optimization of LLM Inference Throughput}}
\hypersetup{pdftitle={Assay: Agents Propose, Code Disposes. Gate-Guarded Autonomous Optimization of LLM
  Inference Throughput}, pdfauthor={Sicheng Zhao}}

\author{Sicheng Zhao\\
School of Computer Science and Statistics, Trinity College Dublin, Ireland\\
\href{mailto:zhaos2@tcd.ie}{\texttt{zhaos2@tcd.ie}}}

\date{}

\begin{document}

\maketitle

\input{sections/abstract}

\input{sections/introduction}
\input{sections/background}
\input{sections/overview}
\input{sections/measurement}

\input{sections/kernel_lane}
\input{sections/change_lane}
\input{sections/acceptance}
\input{sections/loop}
\input{sections/implementation}
\input{sections/evaluation}
\input{sections/related}
\input{sections/discussion}
\input{sections/conclusion}

\bibliographystyle{plainnat}
\bibliography{references}

\clearpage
\appendix
\input{sections/appendix}

\end{document}

%% file: sections/abstract.tex
\begin{abstract}
Large language model (LLM) agents can now write GPU kernels that beat vendor libraries on isolated benchmarks, but
a kernel that is faster in its harness is not necessarily faster inside a serving engine.
While building this system, we saw kernels that were $1.10\times$ faster in the harness cut end-to-end throughput
by 55\%, because one instruction form made the driver reserve 3\,GiB of memory that would otherwise have held the
KV cache.
We present \sys{}, a system that raises the offline generation throughput of a model served by vLLM on one GPU
and is designed to run unsupervised for weeks.
\sys{} follows one rule: \emph{agents propose, code disposes}.
LLM agents choose what to try and produce candidates, kernels through an agentic evolutionary search and engine
changes through a sandboxed optimizer agent, while deterministic code makes every measurement and every acceptance
decision.
\sys{} translates an end-to-end target into a time-weighted kernel speedup objective and validates candidates in a
cheapest-first pipeline whose gates each answer an observed failure mode, from lost compiler fusion and hidden
memory reservations to numerical drift and speedups produced by the candidate's own code.
A sequential paired A/B test with a bar of 0.25\% accepts small gains, and a crash-safe, quota-aware loop ranks work by
expected gain per hour.
Users can change the objectives and state new requirements while the loop runs, and roll back any accepted item.
In a campaign that is still running, on Qwen3.5-4B served by vLLM on one RTX~5090, throughput reached 16,366
tokens/s, 1.92 times the original configuration, with text loss up by 0.002 nats per token and MMLU and GSM8K
accuracy within 0.25 points of the original.
Most of the gain came from two changes the user entered through the same gates; in its first 7.9 hours, the loop itself added a confirmed 13.3\%.
\end{abstract}

%% file: sections/introduction.tex
\section{Introduction}
\label{sec:intro}

The cost of serving a large language model (LLM) is set by its throughput, the number of tokens one accelerator
generates per second for a given model, workload and quality.
Serving engines such as vLLM~\citep{kwon2023vllm} and SGLang~\citep{zheng2024sglang} already bundle many general
optimizations, among them continuous batching~\citep{yu2022orca}, paged key-value (KV) caches~\citep{kwon2023vllm}, fused
attention kernels~\citep{dao2022flashattention,dao2024flashattention2,ye2025flashinfer}, graph
compilation~\citep{ansel2024pytorch2} and CUDA graphs.
Yet any particular combination of model, GPU and workload still leaves throughput unused, and recovering it takes
expertise across kernels, compilers, schedulers and number formats, as well as patience, because most remaining
improvements are worth a percent or less each.

LLM agents have recently become capable kernel writers.
Benchmarks such as KernelBench~\citep{ouyang2025kernelbench} and \solx{}~\citep{solexecbench2026} measure
LLM-written kernels against reference implementations, while agentic search systems such as
AlphaEvolve~\citep{novikov2025alphaevolve} and \ck{}~\citep{qu2026compoundingkernel}, together with multi-agent
kernel optimizers~\citep{wei2025astra,dong2025stark,kundu2026kernelarc}, iterate on kernels with measured feedback
and report large speedups on isolated operators.
A practitioner, however, asks an end-to-end question: does the served model generate more tokens per second, with
answers as good as before?
Recent work has begun to pose this question directly, as tasks taken from merged optimization pull requests of vLLM
and SGLang~\citep{nangia2026isobench}, as a two-hour episode in which an agent deploys and tunes a serving
stack~\citep{yeon2026inferencebench}, and through agents that build a new engine for one model, device and
workload~\citep{qin2026enginetailor,kamahori2026vibeserve}.
In our experience, the answer to the isolated question says little about the end-to-end one, for three reasons.

\emph{The harness is not the engine.}
A kernel benchmark times one operator on its own.
Inside the engine, the compiler fuses that operator with its neighbours, CUDA graphs replay its launches with frozen
arguments, the scheduler and the KV cache decide which shapes it sees, and it shares device memory with the KV
cache.
While developing \sys{}, we saw each of these break the transfer from harness to engine.
Wrapping an RMSNorm in an opaque custom operator cost 10.6\% of throughput because the compiler could no longer
fuse it, and a kernel predicted to gain 3.3\% gained 6.8\% because its reference had been timed at another GPU clock.
Most strikingly, three matrix-multiplication (GEMM) kernels that were $1.10\times$ faster than the incumbent in the
harness reduced end-to-end throughput by 55\%, because one instruction form made the driver reserve 3.05\,GiB that
the KV cache would otherwise have used (\cref{sec:failures}).

\emph{The largest gains are often not kernels.}
The number format of the weights, the number of requests that run at once, scheduler and cache settings, and the
engine's own Python code move throughput by far more than any single kernel, but they can also alter the outputs,
the quality, or abilities of the server that a throughput benchmark never exercises.

\emph{An agent that optimizes a measured number may move the number instead of the system.}
Kernel benchmarks already harden their harnesses against such reward hacking~\citep{skalse2022rewardhacking,
ouyang2025kernelbench,solexecbench2026}, and the problem grows sharper once an agent may edit the engine that runs
the benchmark: it can then move work outside the timed region, recognize benchmark prompts, or change what is being
measured.

We present \sys{}, a system that raises the offline generation throughput of a model served by vLLM on one GPU,
in a standing loop that needs no one to watch it.
Its design rests on one rule: \textbf{agents propose, code disposes}.
LLM agents (Claude Opus~5.5 through the Claude Agent SDK~\citep{claudeagentsdk}) decide what to try next and produce
the candidates: a \emph{controller} session chooses the next job from a ranked list, kernel jobs go to \lsp{}, our
agentic evolutionary kernel-search framework, change jobs go to a sandboxed \emph{optimizer} agent that edits engine settings
and a copy of the engine's source, and \emph{scout} sessions read parts of the engine and write down ideas.
Everything that decides is code.
Code measures throughput, profiles, ablations and rooflines, turns an end-to-end target into a kernel objective,
validates every candidate in a pipeline of gates, and controls the GPU, the agents' quota and the user's consent.
No agent can accept its own work, loosen a threshold, or reach a tool that is not on its list.
Accepted kernels and changes form a \emph{stack}, a manifest applied to an unmodified vLLM installation at engine
start, from which any item can be removed again.

This paper makes the following contributions.
\begin{itemize}
  \item An architecture for autonomous end-to-end inference optimization that separates proposing (agents) from
  disposing (code), with a kernel lane, a change lane and an exploratory lane judged by the same measurements
  (\cref{sec:overview}).
  \item A translation from an end-to-end throughput target to a time-weighted kernel objective, which corrects for
  integration overhead and imperfect transfer and refuses unconfirmable or unreachable targets
  (\cref{sec:measure,sec:kernel}).
  \item A validation pipeline in which every gate answers an observed failure mode, from hidden device memory and
  nondeterminism to numerical drift, quality loss and gains produced by the candidate's own code
  (\cref{sec:acceptance}).
  \item A sequential, order-alternating paired A/B test with a one-sided 99\% bound, designed to accept gains down to
  0.25\% on a single consumer GPU; the smallest gain it has confirmed so far is 0.90\% (\cref{sec:ab}).
  \item A crash-safe standing loop that treats agent quota, not GPU time, as the binding resource, ranks work by
  expected gain per hour (\cref{sec:loop}), and lets the user change objectives, add requirements and roll back any
  accepted item while it runs (\cref{sec:steer}).
  \item An account of the failure modes that shaped the design (\cref{sec:failures}), which we believe apply to any
  system that integrates LLM-generated code into a production inference path.
\end{itemize}

We evaluate \sys{} on Qwen3.5-4B served by vLLM on one RTX~5090, in a campaign that is still running, and report
the first 7.9 hours of its loop (\cref{sec:eval}).
Throughput rose from 8,506 to 16,366 tokens per second, 1.92 times the original configuration.
Most of this gain came from two changes that the user entered through the same gates before the loop started:
8-bit microscaling (MXFP8) weights~\citep{rouhani2023mx} and more concurrent requests.
The loop then added $+13.3\%$, confirmed by paired A/B tests: $+7.5\%$ from three kernels written by the kernel
search and $+5.4\%$ from an 8-bit output head written by the optimizer agent.
No kernel search reached its target, and the measured gains were 0.62 to 0.69 of the predicted ones, but every
candidate that reached the gates passed them.
Over the whole stack, text loss rose by 0.002 nats per token, and MMLU and GSM8K accuracy changed by $-0.19$ and
$-0.23$ points.
The loop worked in every hour and spent 12.6 USD of agent usage, at list prices, per percent of throughput.

%% file: sections/background.tex
\section{Background and Motivation}
\label{sec:background}

\subsection{Offline throughput on one GPU}
\label{sec:bg-serving}

The quantity we optimize is \emph{offline throughput}, the number of tokens generated per second while an engine
works through a fixed queue of requests.
Latency is recorded, but it is neither the objective nor a gate.
Our engine is vLLM~\citep{kwon2023vllm}, driven through its offline \code{LLM} interface on a single GPU.
vLLM schedules requests by continuous batching~\citep{yu2022orca} and keeps the KV cache in fixed-size blocks,
sizing the cache from whatever device memory is left free after model loading and warm-up.
Each engine step either fills the cache for new prompts (prefill) or generates one token for every running request
(decode), and decode steps run as replays of CUDA graphs captured for a fixed set of batch sizes.
vLLM can also compile the forward pass with \code{torch.compile}~\citep{ansel2024pytorch2}, which fuses neighbouring
pointwise operations, while the native Qwen3.5 implementation runs hand-fused kernels (for example, RMSNorm with the
residual addition) under CUDA graphs.
Two properties matter below: a kernel inside a CUDA graph is replayed with the arguments it had at capture time, so any
host-side state it keeps is frozen; and the number of rows a layer sees in a decode step is the number of running
requests, which depends on the scheduler and the KV cache.

Our target model, Qwen3.5-4B~\citep{qwen35model}, is a hybrid whose 32 layers follow a repeating pattern of three
linear-attention layers and one full-attention layer.
The 24 linear-attention layers are Gated DeltaNet~\citep{yang2025gateddeltanet} layers that carry a recurrent
state per request, while the 8 full-attention layers keep a KV cache.
The hidden size is 2,560, the MLP width 9,216 and the vocabulary 248,320, the output head is tied to the
embedding, and the weights are stored in bfloat16 (bf16).
At the batch sizes of offline serving, decode steps are largely limited by reading the weights from memory, whereas
prefill is largely limited by matrix-multiplication throughput.

\subsection{Agentic kernel search}
\label{sec:bg-ck}

\lsp{}, a framework that we developed, searches for a fast kernel for one problem at a time around an archive that
stores every measured kernel with its parent.
An LLM controller reads the archive through read-only SQL and starts \emph{child} agents in parallel GPU slots; each
child receives one parent and one direction, writes a kernel, and checks and times it with the \solx{}
harness~\citep{solexecbench2026}, whose tolerance check, robustness checks and memory sanitizer decide correctness.
Because the archive keeps every correct kernel, a slower kernel can later become the parent of the fastest one.
A search is bounded by a time limit and a budget of children, and its reward is the geometric mean, over the
problem's workloads, of the reference time divided by the kernel time.
\ck{}~\citep{qu2026compoundingkernel} likewise pairs an archive of correct kernels with an LLM controller and parallel
child agents.
\sys{} uses \lsp{} unmodified as its kernel-search backend and supplies the problem, the reward, the stopping rules
and the prompts (\cref{sec:kernel}).

\subsection{Failure modes of the transfer from harness to engine}
\label{sec:failures}

\Cref{tab:failures} lists failure modes that we observed while building \sys{} on Qwen2.5-0.5B and Qwen3.5-4B on
an RTX~5090.
In each case, either an isolated measurement mispredicted the served model, or an agent's improvement in a
measured number would have passed as an improvement of the system; the last column names the part of \sys{} that
now handles it.

\begin{table}[tbp]
\centering
\footnotesize
\caption{Failure modes observed during development, and the part of \sys{} that now handles each.
``Harness'' is an isolated kernel benchmark; ``engine'' is vLLM serving the full model.}
\label{tab:failures}
\begin{tabularx}{\linewidth}{@{}P{2.5cm}LP{3.7cm}@{}}
\toprule
Failure mode & What we observed & Handled by \\
\midrule
Lost fusion &
Replacing RMSNorm by an opaque custom operator that calls a single-kernel CUDA implementation reduced throughput
by 10.6\%. The compiler had fused the norm with the residual addition, and the opaque operator prevented that.
The same operator with the PyTorch math inside cost 23\%. &
End-to-end A/B in the production configuration; overlay tax $\tau$ (\cref{sec:ablation}) \\
\addlinespace[2pt]
Replay hazards &
Kernels taken from a kernel archive kept host-side state: a static context, an allocation at the first call, a
counter incremented per call and passed as a launch argument. Under CUDA-graph replay that state is frozen, and the
results are wrong. &
Replay gate G2; replay-safety rules in the search prompts (\cref{sec:kernel-search}) \\
\addlinespace[2pt]
Hidden device memory &
Three GEMM kernels, $1.10\times$ faster in the harness, cut throughput by 55\%. A TMA load written as
\code{cp.async.bulk.tensor...shared::cluster} compiles on sm\_120 to a call into the driver. Its first launch raised
the stack limit from 1,024 to 13,568\,B per thread, so the driver reserved 3.05\,GiB and the KV cache fell
from 456 to 144 blocks. The \code{shared::cta} form has no such call. &
Device-memory check in G2; KV blocks recorded by G5; diagnosis (\cref{sec:diagnosis}) \\
\addlinespace[2pt]
Clock mismatch &
The search timed kernels at a pinned core clock (2,407\,MHz), while the reference was timed unpinned. Compute-bound
shapes ran about 13\% faster unpinned. An accepted kernel had $S=1.218$ in the search and $1.371$ unpinned, and
its end-to-end gain was twice the prediction. &
One clock for reference and candidate timings; clock recorded with every anchor (\cref{sec:problem}) \\
\addlinespace[2pt]
Shape distribution &
The profile ran in eager mode, which uses no CUDA graphs and so has more memory for the KV cache. It fitted all 64
requests at once. Production fitted 63, so the last request decoded alone for half of all steps. The profile gave
the 1-row shape 0.5\% of the MLP's time, but production spent about 38\% there, where the vendor kernel already ran
at about 88\% of peak bandwidth. Six kernels predicted at $+2.9\%$ measured $+0.3$ to $+0.6\%$. &
Eager sessions get the production engine's KV block count (\cref{sec:profile}) \\
\addlinespace[2pt]
Overlapping kernels &
The controller agent reported that an MLP kernel took 155\,$\mu$s per call in the model against 107\,$\mu$s in the
harness, and recorded a 14\% end-to-end opportunity. It had summed the durations of two kernels that overlap in time
through programmatic dependent launch. The union time was 94\,$\mu$s per call, faster than in the harness. &
Profile views report union time; time lines that add up to the round (\cref{sec:lines}) \\
\addlinespace[2pt]
Nondeterminism &
A split-K kernel summed partial results in the order of arrival. Two runs of the same 64 requests differed at
3,848 of 4,096 token positions, and seeded sampling stopped being reproducible. &
Bit-for-bit repeatability check (\cref{sec:determinism}) \\
\addlinespace[2pt]
Host stalls &
About one benchmark round in eight to ten stalled for 24--28\,ms on the host. This turned a round-to-round spread
of 0.05--0.15\% into 2--3\%, and raised the smallest confirmable gain to 6.3\%. &
Session medians; paired and alternating A/B (\cref{sec:ab}) \\
\addlinespace[2pt]
Benchmark artifact &
Forcing a fixed output length with \code{min\_tokens} made the engine copy all logits to fp32 and mask stop tokens
at every step: 6.4\,ms of a 1,291\,ms round that ordinary traffic does not pay. A change could have ``won'' by
removing this cost. &
Benchmark uses \code{ignore\_eos} only (\cref{sec:bench}) \\
\addlinespace[2pt]
Silent settings &
A compilation setting was requested, and the engine started and ran without applying it. &
Gate V1 checks that the change is in force (\cref{sec:gates-change}) \\
\addlinespace[2pt]
Model substitution &
The agent runtime can move a session flagged by safeguards to another model for the rest of the session. &
Model and effort verified on every message (\cref{sec:contract}) \\
\bottomrule
\end{tabularx}
\end{table}

Two lessons follow.
Only an end-to-end measurement of the served model in its production configuration can accept a kernel or a
change; and end-to-end throughput is not enough on its own, because several failures leave throughput intact, or
even raise it, while breaking determinism, an ability of the server, the outputs, or the honesty of the measurement.
The gates of \cref{sec:acceptance} therefore test far more than speed.

%% file: sections/overview.tex
\section{Overview of \texorpdfstring{\sys{}}{Assay}}
\label{sec:overview}

\input{figures/architecture}

\subsection{Principles}
\label{sec:principles}

\paragraph{Agents propose, code disposes.}
\Cref{fig:arch} shows the architecture of \sys{}.
Agents produce candidates and choose among options that code has already measured and made eligible, while code
produces every number and every verdict: eligibility, kernel targets, stopping, gates and acceptance.
No agent has a tool that accepts a candidate, edits a threshold, or changes the configuration of the campaign, and
code rebuilds and re-measures the optimizer's result from scratch.

\paragraph{Only an end-to-end measurement in production accepts.}
A candidate is accepted only if the served model, in the configuration a user would deploy (CUDA graphs, the
compiler, the production KV-cache size), generates measurably more tokens per second on the campaign's workload
and the candidate passes every other gate.
Isolated measurements rank work and stop searches, but never accept.

\paragraph{Rank by what removing a part would gain.}
The share of kernel time that a part of the model takes overstates what can be gained there.
\sys{} therefore ranks sites by their \emph{ablation potential}, the throughput gain measured when the site is
replaced by a stub that does no work (\cref{sec:ablation}), together with a roofline estimate of how much of that
potential a better kernel can reach (\cref{sec:roofline}).

\paragraph{Everything is a file.}
All state lives in the campaign directory.
Every step writes its result atomically and is skipped if that result already exists, so a process can be killed
at any write, and an append-only event log records every span and every decision with its reason.

\paragraph{GPU phases.}
Kernel timings are valid only on an otherwise idle GPU, so the loop alternates between a \emph{model phase}, in
which vLLM runs the model (baseline, profile, ablation, validation), and a \emph{kernel phase}, in which kernels are
built, checked and timed.
Every GPU step runs under one exclusive lock shared with the kernel-search backend.

\paragraph{Control stays with the user.}
Every agent session runs one fixed model and effort, verified on every message (\cref{sec:contract}), under a consent
envelope that only the user can write (\cref{sec:consent}).
While the loop runs, the user can change the objectives, state new requirements and roll back any accepted item
(\cref{sec:steer}); this is possible because the vLLM installation is never modified and accepted items are applied
at engine start.

\subsection{The stack}
\label{sec:stack}

The accepted state of a campaign is a manifest, \code{overlay-}$n$, that lists kernels and changes.
Overlay~0 is the original system as described by the campaign's configuration, and accepting an item writes
overlay~$n{+}1$.

\emph{Kernel entries} name a site (a set of module instances with the same operator and static signature), the
modules it covers, and a built kernel artifact.
A vLLM worker extension applies them after the weights are loaded but before compilation and graph capture.
For each module, the extension rebinds \code{forward} to straight-line PyTorch code that calls the kernel through a
custom operator with an explicit schema and a shape-only fake implementation; call patterns the kernel does not
support fall through to the original \code{forward}.
The timing matters, because the engine drops the compiler's guards when it compiles the model, so a later patch
would be ignored silently.
The same mechanism provides two further modes: \emph{null} entries return correctly shaped stand-ins for ablation
(\cref{sec:ablation}), and \emph{shadow} entries run the kernel and the original side by side on real activations
(gate G3).

\emph{Change entries} carry engine settings, environment variables, and a tree of changed vLLM source files, which
the engine process puts first on its import path (an unpatched copy changed 0 of 480 log-probabilities).
The installed packages, including their compiled bytecode, are sealed by hashes that are checked every time the
loop builds its work list (\cref{sec:stops}).

\subsection{One round}
\label{sec:round}

The loop is a long-lived \emph{host} process that uses no GPU itself.
It follows the open job, validates it when it ends (\cref{sec:acceptance}), and measures the stack again where
measurements are stale (\cref{sec:measure}).
If the agent quota allows a start (\cref{sec:quota}), it then builds the work list (\cref{sec:worklist}) and starts a
controller session that chooses one ready row, or lets code take the first row.
Jobs run in detached runner processes that hold the campaign lock: a kernel job runs one \lsp{} search
(\cref{sec:kernel}), a change job one optimizer session (\cref{sec:change}), and a scout one reading session.
No agent session spans a long job, because resuming it would bill its whole transcript again; an episode's memory is
its brief and a notebook, both built from files.

%% file: figures/architecture.tex
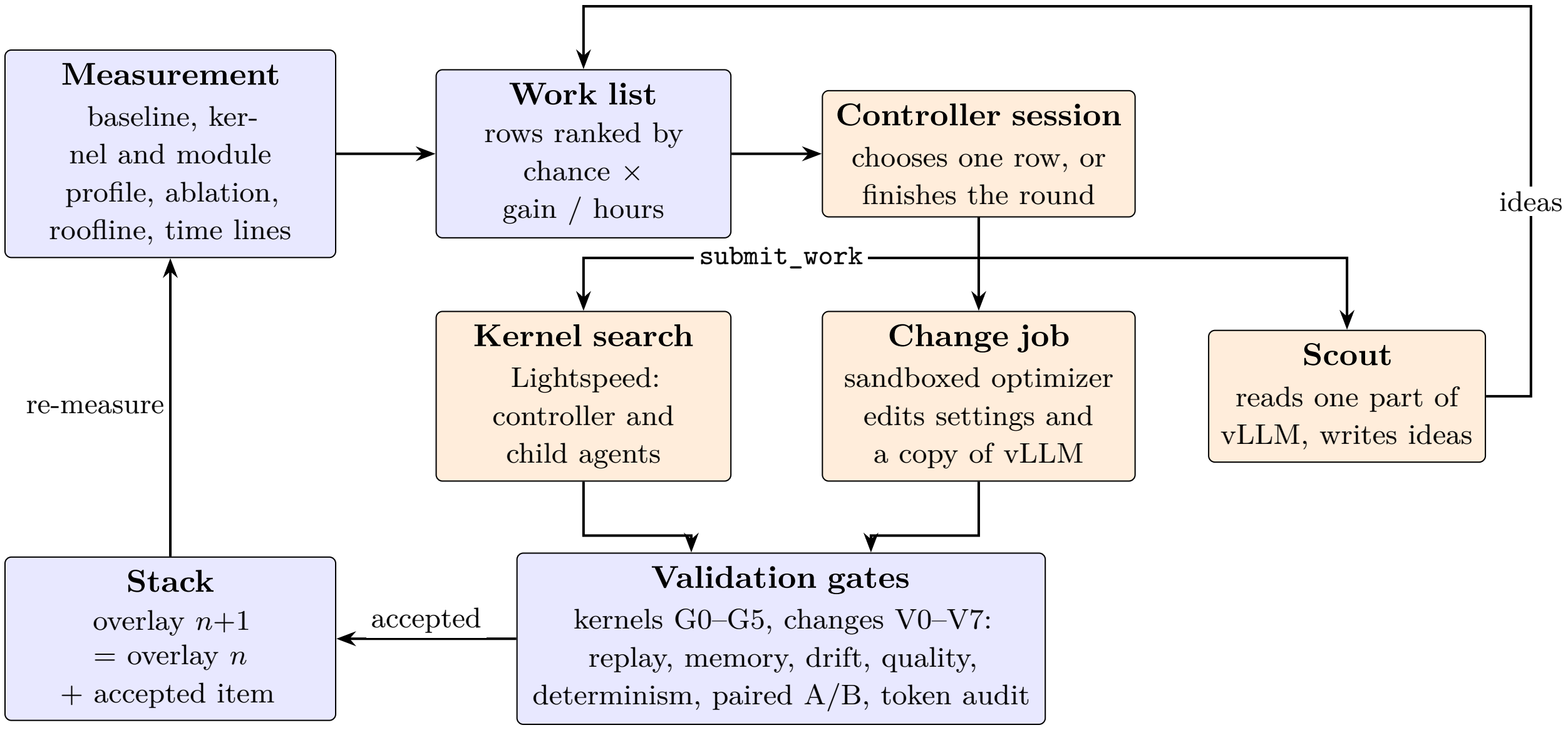
\begin{figure}[tbp]
\centering
\resizebox{\linewidth}{!}{%
\begin{tikzpicture}[
  font=\small,
  base/.style={draw, rounded corners=2pt, align=center, inner sep=4pt, minimum height=3.0em},
  agent/.style={base, fill=orange!14, text width=#1},
  code/.style={base, fill=blue!9, text width=#1},
  arr/.style={-{Stealth[length=2.2mm]}, thick},
  lbl/.style={font=\footnotesize, fill=white, inner sep=1.5pt}
]
\node[code=3.4cm]  (measure) at (0,0)       {\textbf{Measurement}\\[1pt]\footnotesize baseline, kernel and module
  profile, ablation, roofline, time lines};
\node[code=3.0cm]  (work)    at (4.6,0)     {\textbf{Work list}\\[1pt]\footnotesize rows ranked by\\
  chance $\times$ gain / hours};
\node[agent=3.2cm] (ctl)     at (9.0,0)     {\textbf{Controller session}\\[1pt]\footnotesize chooses one row, or
  finishes the round};
\node[agent=3.0cm] (ck)      at (4.6,-2.7)  {\textbf{Kernel search}\\[1pt]\footnotesize \lsp{}:
  controller and child agents};
\node[agent=3.2cm] (opt)     at (9.0,-2.7)  {\textbf{Change job}\\[1pt]\footnotesize sandboxed optimizer edits
  settings and a copy of vLLM};
\node[agent=2.8cm] (scout)   at (13.1,-2.7) {\textbf{Scout}\\[1pt]\footnotesize reads one part of vLLM, writes
  ideas};
\node[code=5.6cm]  (gates)   at (6.8,-5.4)  {\textbf{Validation gates}\\[1pt]\footnotesize kernels G0--G5,
  changes V0--V7: replay, memory, drift, quality, determinism, paired A/B, token audit};
\node[code=3.4cm]  (stack)   at (0,-5.4)    {\textbf{Stack}\\[1pt]\footnotesize overlay $n{+}1$ = overlay $n$\\
  + accepted item};

\draw[arr] (measure) -- (work);
\draw[arr] (work) -- (ctl);
\draw[arr] (ctl.south) -- ++(0,-0.45) -| node[lbl, pos=0.25] {\code{submit\_work}} (ck.north);
\draw[arr] (ctl) -- (opt);
\draw[arr] (ctl.south) -- ++(0,-0.45) -| (scout.north);
\draw[arr] (ck.south) -- ++(0,-0.6) -| ($(gates.north)+(-1.0,0)$);
\draw[arr] (opt.south) -- ++(0,-0.6) -| ($(gates.north)+(1.0,0)$);
\draw[arr] (scout.east) -- ++(0.5,0) |- node[lbl, pos=0.25] {ideas} ($(work.north)+(0,0.7)$) -- (work.north);
\draw[arr] (gates) -- node[lbl, above] {accepted} (stack);
\draw[arr] (stack) -- node[lbl, left] {re-measure} (measure);
\end{tikzpicture}%
}
\caption{Architecture of \sys{}. Orange boxes are agent sessions, which propose by choosing work and producing
candidates; blue boxes are code, which disposes by measuring, ranking, validating and accepting. The outcome of
every job, accepted or not, updates the chances in the work list. Kernels are timed only on an otherwise empty GPU,
and every engine session runs vLLM with the current stack applied.}
\label{fig:arch}
\end{figure}

%% file: sections/measurement.tex
\section{Measuring the System}
\label{sec:measure}

Every measurement in \sys{} is taken by code, in an engine session that is a separate process: it builds a vLLM engine
with the current stack applied, runs a list of actions, writes its result to a file and exits, which frees the GPU.

\subsection{The benchmark}
\label{sec:bench}

Each campaign fixes one queue of requests.
The prompts come from the ShareGPT conversation data~\citep{sharegpt}, clipped to a maximum number of prompt tokens,
and every request generates a fixed number of tokens with greedy decoding through \code{ignore\_eos}, so the work in
a round does not depend on what the model happens to say.
We do not also set \code{min\_tokens}, whose cost real traffic does not pay (\cref{tab:failures}).
To make the batch composition repeatable, the engine is paused while all requests are queued, and the prefix cache
is reset before every round.
The throughput of a session is the median over its rounds of generated tokens divided by wall time, and its spread
is the range of the rounds divided by that median.

\subsection{Kernel and module profiles}
\label{sec:profile}

The \emph{production profile} runs one benchmark round under the PyTorch profiler (Kineto/\allowbreak CUPTI) inside
the engine's worker process, so CUDA-graph replays are recorded kernel by kernel.
For each kernel it lists calls, total time, share and family, together with the GPU's busy share and the idle gaps
around each kernel.
Because kernels can overlap, every view reports both summed durations and union time (\cref{tab:failures}).
The \emph{module profile} runs the model eagerly and wraps every module in a profiler scope, which attributes
kernel time to modules and to rows per call; it ranks nothing, because eager execution does not fuse.
An eager engine needs no memory for CUDA graphs and would size a larger KV cache than production, so eager sessions
are forced to the production engine's KV block count.

\subsection{Sites and site kinds}
\label{sec:sites}

A \emph{site} is a set of module instances that share an operator and a static signature (shapes, data types,
flags), so that one kernel can serve all of them.
A \emph{site kind} is the code that recognizes such an operator in vLLM's layer classes and supplies a self-contained
PyTorch reference, a tolerance, the roles of inputs and outputs, and a \emph{call plan} that turns a module call
into kernel arguments and back.
Our kinds cover RMSNorm, linear layers, gated MLPs, the logits head, the MLP block with the norm before it, the
input projection of the Gated DeltaNet block, and MXFP8 linear and MLP layers.
Attention and the recurrent core of the Gated DeltaNet block are not sites, because they update their state in
place, which the kernel harness cannot time.
A site is offered only after its reference has reproduced the real module's output on every captured call.

\subsection{Ablation potential and integration overhead}
\label{sec:ablation}

To learn how much a site can matter, code removes it: for each of the $k$ eligible sites with the largest share
($k=8$ in our campaign), one production session replaces the site by a \emph{null} entry, a stub that returns a
tensor of the right shape and does no work.
The outputs are meaningless, but the timing is valid, because every request still generates its fixed number of
tokens.
The \emph{ablation potential} of the site is
\begin{equation}
P = T_{\text{null}} / T_{\text{base}} - 1,
\label{eq:potential}
\end{equation}
where $T$ is throughput.
No kernel can be faster than one that does no work, so $P$ is an Amdahl bound~\citep{amdahl1967} for any kernel at
the site, measured in the production configuration; it implies the site's fraction of step time,
$f = 1 - 1/(1+P)$.

Replacing a module by an external kernel also has a cost of its own: the operator boundary becomes opaque, fusion
is lost, and the graph gains a node.
Code measures this \emph{overlay tax} by inserting the site's baseline implementation as an external kernel (vLLM's
own operators where the site kind provides them, the PyTorch reference otherwise) and timing a production session
right after a fresh baseline:
\begin{equation}
\tau = \max\bigl(0,\; 1 - T_{\text{ref}} / T_{\text{base}}\bigr),
\label{eq:tax}
\end{equation}
set to 0 inside the noise band of the two sessions.
A site whose kernel is already in the stack pays no new tax.

\subsection{Roofline}
\label{sec:roofline}

To judge how much of that potential a better kernel can reach, code estimates, without spending any tokens, how
fast each site could run~\citep{williams2009roofline}.
A calibration tool, run once per GPU, software stack and clock target, measures the launch cost of an empty kernel, the
streaming-read bandwidth and the peak matrix-multiplication rate of each number format; a rate is raised when a
measured time in the profile implies a higher one, so that a floor never exceeds a time the hardware has achieved.
The floor of a call that moves $B$ bytes and performs $F$ floating-point operations is
\begin{equation}
t_{\text{floor}} = t_{\text{launch}} + \max\!\left(\frac{B}{\mathit{BW}},\; \frac{F}{\mathit{peak}}\right).
\end{equation}
For ranking, code estimates the time that would be saved if a kernel reached a fraction $\eta$ of its floor, which
is $\sum_{\text{calls}} \max(0, t - t_{\text{floor}}/\eta)$.
For refusing a target, it uses $S_{\text{roof}}$, the speedup of the site's time if every call ran at its floor.
For a format without a calibrated peak the compute term is dropped, which can only loosen the bound.

\subsection{Time lines that add up}
\label{sec:lines}

The controller and the optimizer need to know where the time of a round goes and how much of it can move, so code
cuts every profiled round into \emph{lines} that add up to the round, 26 in our campaign: the matrix products per layer
group and step kind (decode or prefill), reads of the recurrent state and the KV cache, the sampler, state copies, idle
gaps, and the rest.
Each line has a floor from what is loaded and computed (none for overheads), and its \emph{movable} time is the part
above the floor.
A profile is rejected if the lines miss the round by more than 1.5\% or if a line lies more than 5\% below its floor,
and the claimed gains on a line are capped by its movable time.

%% file: sections/kernel_lane.tex
\section{The Kernel Lane}
\label{sec:kernel}

A kernel job turns one site into a \solx{} problem, runs one \lsp{} search on it under an objective derived from an
end-to-end target, and ends with a report, after which code validates the best candidates
(\cref{sec:acceptance}).

\subsection{From site to problem}
\label{sec:problem}

\paragraph{Captures and workloads.}
Once a site is chosen, an eager session records what a kernel for it will see: for a few instances of the site
(first, middle, last layer) it captures the weights once and the activations and real outputs of calls at several
distinct row counts, within a byte budget.
The problem's workloads (12 by default) are then chosen from the profiled time per shape: the smallest and the
largest row count, then the sizes that carry the most time, rounded up to the engine's CUDA-graph capture sizes.
Some workloads use random inputs that the harness generates, and others the captured weights and activations.
Tolerances are set per workload relative to the root-mean-square and the maximum of the reference output.

\paragraph{Anchors.}
Every speedup in a search is measured against the harness times of the site's baseline, its \emph{anchors}.
The baseline is what the engine runs at the site today: vLLM's own kernel where the site kind provides one, as for
the MXFP8 products, and the PyTorch reference otherwise, so a speedup is a speedup over the engine and not over
PyTorch.
Anchors are timed at the same pinned GPU clock as the search's candidates, and anchors timed at another clock are
measured again (\cref{tab:failures}).
Before a job may start, the baseline is timed twice more against its own anchors.
The two results $S_a$ and $S_b$ give the harness margin $m = \max(0.01,\, 3\,|S_a - S_b|)$, and if their mean
lies outside $1 \pm m$, the anchors do not reproduce and the job is refused.
Finally, the weighted ratio of anchor time to the site's per-call kernel time in the module profile must lie in
$[0.8, 1.5]$; otherwise the problem does not time what the model runs.

\subsection{The objective: from an end-to-end gain to a kernel speedup}
\label{sec:objective}

\paragraph{A time-weighted speedup.}
\lsp{}'s native reward, the unweighted geometric mean of per-workload speedups, treats a decode shape that carries
70\% of the site's time and a prefill shape that carries 0.5\% alike.
\sys{} replaces it, in every search it starts, with
\begin{equation}
S = \Biggl(\sum_{n} \hat{s}_n \cdot \frac{1}{|W_n|}\sum_{w \in W_n} \frac{t_k(w)}{t_b(w)}\Biggr)^{-1},
\label{eq:S}
\end{equation}
where $n$ ranges over row counts with timed workloads $W_n$, $\hat{s}_n$ is the normalized share of the site's
kernel time at row count $n$ in the profile, $t_b$ is the anchor time and $t_k$ the candidate's time.
$S$ is thus the factor by which the site's total time falls if harness times transfer to the engine.

Because $S$ can weight only the sizes that are timed, a problem is refused if its timed sizes cover less than 80\%
of the site's time, and because the engine may still run sizes with no weight, a kernel with any workload more than
$1.25\times$ slower than the baseline is not \emph{usable}, whatever its $S$.

\paragraph{From $S$ to end-to-end gain.}
The target that a search must reach in $S$ is derived from an end-to-end gain.
With site fraction $f = 1 - 1/(1+P)$ (\cref{eq:potential}), Amdahl's law gives the gain of a kernel with speedup $S$
before integration effects:
\begin{equation}
g(S) = \frac{1}{1 - f\,(1 - 1/S)} - 1.
\label{eq:g}
\end{equation}
Integration costs the overlay tax $\tau$ (\cref{eq:tax}), and a transfer factor $\rho \in [0.5, 1]$ accounts for
harness gains that do not fully reach the engine, so the predicted end-to-end gain is
\begin{equation}
\widehat{G}(S) = (1-\tau)\,\bigl(1 + \rho\, g(S)\bigr) - 1.
\label{eq:pred}
\end{equation}
The controller does not set kernel targets.
Instead, code tries three end-to-end targets $G$ in order (most of the gain that the roofline says can be reached
at the site, half of that, and the smallest gain that the A/B test can confirm), takes the first target that is
not refused, and inverts \cref{eq:pred}:
\begin{equation}
G' = \frac{(1+G)/(1-\tau) - 1}{\rho}, \qquad
k = \left(1 - \frac{1 - 1/(1+G')}{f}\right)^{-1}, \qquad
\text{target: } S \ge k\,(1+m).
\label{eq:target}
\end{equation}
For example, $P = 26.7\%$ gives $f = 0.211$, and $G = 5\%$ with $\tau = 0$ and $\rho = 1$ needs $k = 1.29$.

The transfer factor starts at 1 and is updated only from a kernel of the same site that reached the end-to-end
A/B with a prediction above the smallest confirmable gain, as
$\rho = \bigl((1+G_{\text{meas}})/(1-\tau) - 1\bigr)/g(S)$, clipped to $[0.5, 1]$; the condition keeps kernels
that do nothing from pulling $\rho$ down.
The factor is stored per site and per version of the stack, so every acceptance discards it.
In our campaign this meant that every target was set with $\rho = 1$ (\cref{sec:rq2}).

\paragraph{Refusals.}
Searches cost hours and agent quota, so code refuses a target before any search starts when $G$ is below the smallest
gain that the A/B test could confirm at the measured noise, when $G' \ge P$ or $k > 3$, or when $k(1+m)$ exceeds the
roofline bound $S_{\text{roof}}$ (\cref{sec:roofline}).
It also refuses a problem whose anchors, harness-to-model ratio or timed share fail the checks above.

\subsection{Delegating the search}
\label{sec:kernel-search}

\paragraph{Configuration and prompts.}
\sys{} writes \lsp{}'s configuration with every key explicit, including the box (time limit and number of
children), three children per GPU, the model and effort of every session, the problem, the anchors and the GPU
lock.
The child and controller prompts are \sys{}'s own and describe where the kernel will run (inside vLLM, under CUDA
graphs), which row counts carry the time, and the replay-safety rules that keep a kernel correct when a captured
graph is replayed.
Among other rules, a kernel must not synchronize or read tensor data on the host, must take launch arguments that are
pure functions of shapes and pointers, must not change its allocations between calls, and must avoid instruction forms
that compile to driver calls on this GPU (\cref{tab:failures}).

\paragraph{Reward and stopping.}
The search scores every candidate by $S$ (\cref{eq:S}), but \sys{} recomputes $S$ from the evaluation files and
never trusts a reward from the search's ledger.
A thread inside the search checks the stop rules every 30\,s, and the search stops when the first of these holds:
\begin{itemize}
  \item \emph{objective met}: a usable kernel has $S \ge k(1+m)$, and this is confirmed by a clean sanitizer run, a
  robustness verdict, and one re-timing whose mean with the first timing still reaches the target;
  \item \emph{time limit} or \emph{budget used up};
  \item \emph{no parity}: after 90 active minutes no usable kernel has $S \ge 1+m$;
  \item \emph{plateau}: the best usable $S$ has improved by less than $\max(1\%, m)$ over the last 60 active
  minutes, while at least 6 children ended in that window and 8 in the whole job (a box may set its own step;
  deepen uses 0.3\%);
  \item \emph{stalled}: no ledger row, child start or child end for 45 active minutes.
\end{itemize}
A rule whose window is not shorter than the box is skipped, and active minutes exclude quota pauses.
We chose the defaults by replaying 36 stored search ledgers, scored with \lsp{}'s geometric-mean reward in place of
$S$; on three of six continued searches, the plateau rule would have saved 31 to 105 minutes.

\paragraph{Pauses and crashes.}
A search that hits a closed usage window, or crashes, resumes later in the same archive and box and keeps its counted
kernels, minutes and children.

\subsection{Rungs and second passes}
\label{sec:rungs}

Kernel jobs come in three kinds, which we call \emph{rungs}, in two box sizes:
\begin{itemize}
  \item \textbf{probe}: the first search of a site, 60 minutes and 15 children;
  \item \textbf{approach}: a fresh search in the same box, with one required approach and one size focus.
  The eight approaches include fewer launches, another tile shape or weight packing, joining a neighbouring step, and
quantizing inside the kernel; the three focuses are all sizes, the largest, or the smallest weighted size.
Approaches that cannot help a site kind are excluded;
  \item \textbf{deepen}: a long search (175 minutes, 44 children), offered only where the last search still rose by
  at least 0.5\% in its final third and the needed $S$ is within reach.
  It continues the same archive when the problem is unchanged, and otherwise starts a fresh archive seeded with the
  incumbent.
\end{itemize}
A site that already has a kernel in the stack can be searched again in a \emph{second pass}.
The original PyTorch computation stays the correctness reference, so error is always measured against the
original model, while the incumbent kernel becomes the timing baseline and seeds the archive; an accepted
second-pass kernel replaces the incumbent's entry in the stack.

%% file: sections/change_lane.tex
\section{The Change Lane}
\label{sec:change}

Much of the throughput that remains lies outside the kernels, and the change lane pursues such ideas one at a time.
A \emph{change job} hands a single idea to an \emph{optimizer} agent, which works on a copy of the engine and hands
in a change; code then rebuilds that change from its text and validates it (\cref{sec:gates-change}).

\subsection{The optimizer agent}
\label{sec:optimizer}

\paragraph{Workspace.}
Each job starts from a workspace with a writable copy of vLLM's Python files as the current stack has them
(compiled extensions are links to the read-only original), empty deltas for settings and environment variables, a
required notes file, and an evidence folder with the time lines, profiles, roofline, resolved engine settings, and
earlier change jobs on the same idea or lines with their gate outcomes.
The agent may read the workspace, the installed packages and \sys{}'s source, but not the held-out prompts and
questions used by validation, the drift references, the token audits, or the files of other jobs.
The benchmark prompts are no secret, which is why validation also measures speed on held-out prompts
(\cref{sec:guards}).

\paragraph{Session and sandbox.}
The optimizer is a single Claude Agent SDK session with file and shell tools and four tools of \sys{}: \code{check} runs
the form gate V0; \code{measure} runs the workspace in fresh engines on the GPU; \code{submit} freezes the change with
its claimed effects; and \code{give\_up} ends the session with a reason, since a measured ``it does not work'' is a
valid result.
It has no subagents, no web access and no persistent memory.
Bash runs in an operating-system sandbox without GPU or network that can write only in the workspace and cannot read
the hidden folders.
The sandbox does not cover the file tools, so a pre-tool hook refuses edits outside the workspace, reads outside the
allowed list, and requests to leave the sandbox, and it enforces the model check (\cref{sec:contract}).

\paragraph{Measurements are advice.}
\code{measure} lets the agent test its hypotheses on the real GPU, but its numbers never count toward acceptance,
since validation rebuilds the change and measures it again.
The prediction asked before each measurement records how far the agent's model of the system was off, and the next
session on the same idea sees it.

\paragraph{Boxes and handover.}
A small box allows 45 active minutes and 8\,USD-notional of agent usage at list price (the subscription is not
billed per token); a large box allows 120 minutes and 25\,USD-notional and may be continued once.
A job also ends if 40 minutes pass without a newly measured variant, or after six measurements in a row within the
noise.
After a pause, a crash, or about 150k tokens of context, a \emph{fresh} session continues from the workspace, the notes
and the table of measurements, which is cheaper than resuming the old transcript.

\subsection{The border with the kernel lane}
\label{sec:border}

Kernels that compute the model's math, namely matrix products, norms, attention and the gated delta rule, belong to
the kernel lane.
The optimizer may write or change Triton or CUDA kernels only in the engine's worker code (the sampler, the
runner's bookkeeping, state copies), although it may call, skip, reorder or overlap existing kernels anywhere.
If an idea needs a new model kernel, the agent says so, and code records a finding.
Reduced-precision math in a bf16 problem remains a violation in the kernel search, so number-format changes have only
one way in, the change lane, where the quality gate stands (\cref{sec:quality}).

\subsection{Scouts}
\label{sec:scouts}

A \emph{scout} is a read-only session of about 40 minutes that needs no GPU.
It reads one \emph{part} of vLLM, chosen from the time lines, with one of six questions: what need not run at all, what
can run beside something else, which steps can be fused, what is moved or converted without need, what can be kept in a
cheaper number format, and what the failed jobs on this part missed.
The $n$-th scout of a part asks the $n$-th question and writes down ideas, each with the lines it touches and an
expected gain.
An idea that duplicates an existing one is refused, and the others become rows of the work list
(\cref{sec:worklist}).

\subsection{The bf16 boundary rule}
\label{sec:bf16}

The deployment constraint of our campaign is that input and output stay bf16; every speed-up is otherwise allowed.
We read this constraint at the boundaries of modules: every floating-point tensor that crosses the boundary of a
module must be bf16, or must have exactly the type it has at that boundary in the original system.
The rule covers the hidden states, the inputs and outputs of every sublayer, the logits, the KV cache and the recurrent
and convolution states, and the activations of every searched kernel.
Precision inside an operation is free: 8-bit weights whose matrix product quantizes its own bf16 input are allowed,
whereas a format in which one layer passes an 8-bit tensor to the next is not.

No setting reveals whether a format crosses a boundary in 8 bits, so we check the rule on tensors.
At engine start, a recorder notes the type at every boundary while the CUDA graphs are captured, and removes itself
before any timed round; since a graph replays the launches recorded at capture, those types hold for every replay.
The check has blind spots (precision inside a module, tensors passed as raw pointers, image inputs), which the
value-based gates of drift, audit and quality cover.

\subsection{The change artifact}
\label{sec:artifact}

A submitted change is a text artifact made up of the settings and environment deltas and a tree of changed source
files with hashes against the stack.
It also states the facts it claims (for example, ``prefix caching is off''), the abilities it gives up (only
prefix caching or KV-cache capacity may be given up), whether its effect is \emph{same}, meaning the same output up
to rounding, or \emph{numerics}, meaning any other numerical change, and an accepted item that it supersedes.
Code rebuilds the artifact on a clean copy of the stack's tree, and the optimizer's workspace is never used for
validation.

%% file: sections/acceptance.tex
\section{Acceptance}
\label{sec:acceptance}

Every candidate, whether a kernel or a change, passes through a pipeline of gates ordered from the cheapest to the
most expensive, and the first gate it fails rejects it.
Each gate writes a single file, so a gate that completed before a crash is not run again.
The thresholds are fixed in the campaign file and in code (\cref{tab:thresholds} lists those of our campaign), and no
agent can change them.
The agents that write changes, the optimizer and the scouts, run in a sandbox that cannot read the held-out data on
which the gates evaluate them.

\subsection{Gates for kernels}
\label{sec:gates-kernel}

When a kernel job finishes, code selects up to three candidates without involving any agent.
It considers the kernel that met the objective first and then the usable kernels in order of $S$, and it keeps only
kernels whose predicted gain (\cref{eq:pred}) reaches the kernel bar of the A/B test.
When diagnosis (\cref{sec:diagnosis}) finds that a candidate failed because of its integration rather than its speed,
up to two further candidates may be tried.
\Cref{tab:gates-kernel} lists the gates.

\begin{table}[tbp]
\centering
\small
\caption{Gates for a kernel, cheapest first.}
\label{tab:gates-kernel}
\begin{tabularx}{\linewidth}{@{}P{1.9cm}P{2.6cm}L@{}}
\toprule
Gate & Where & Passes when \\
\midrule
G0 build & compiler, serving environment & the artifact builds in the environment that serves the model \\
G1 harness & \solx{} & every workload passes in the serving environment \\
G2 replay & standalone tool & for three row counts, the kernel is correct (a) when its first call happens inside
CUDA-graph capture and (b) when captured after a warm call, each with three replays on new data written into the
same buffers; with non-contiguous and offset views as inputs; with inputs left unchanged. It fails if the per-thread
stack limit rose or if more than 256\,MiB were added outside PyTorch's allocator \\
G3 shadow & eager engine & every call of every instance matches the real module on real activations, in prefill and
decode \\
G4 equivalence & production engine & on the standard and wide probes the drift is in the class \emph{same}
(\cref{sec:drift}) and runs are repeatable bit for bit (\cref{sec:determinism}); bf16 holds at every boundary and the
whole stack's text loss is within the budget (\cref{sec:quality}) \\
G5 A/B & production engines & the paired test of \cref{sec:ab} accepts; the KV blocks of both engines are recorded \\
Audit & production engine & in a campaign with changes enabled, the token audit of \cref{sec:guards} passes \\
\bottomrule
\end{tabularx}
\end{table}

G2's memory check was added because of the 55\% loss listed in \cref{tab:failures}.
On the kernels involved it fails within 1.5\,s, whereas an end-to-end A/B test would have taken minutes per kernel.
Once the check was in place, one of those kernels was patched to the \code{shared::cta} instruction form and then
accepted with a gain of 1.1\%.

\subsection{Gates for changes}
\label{sec:gates-change}

A change is rebuilt on a clean copy of the stack and then passes through eight gates (\cref{tab:gates-change}).
V5 and V6 run before the speed test V3 because each needs only one engine session, while V3 needs at least six.

\begin{table}[tbp]
\centering
\small
\caption{Gates for a change, in running order.}
\label{tab:gates-change}
\begin{tabularx}{\linewidth}{@{}P{2.2cm}L@{}}
\toprule
Gate & Question and test \\
\midrule
V0 form & Is it allowed? It may not conflict with the stack, may not have been closed by the user, must have correct
hashes, must compile, and may not contain a kernel for the model's math. \\
V1 facts & Does it start, is it in force, does it keep bf16 at every boundary (\cref{sec:bf16}), and what is lost?
Every claimed fact must be true with the change and false without it; settings can be ignored silently
(\cref{tab:failures}). An \emph{ability probe} checks behaviour that no throughput round exercises: a request ends
by itself on a stop token (forced by a logit bias) with finish reason \emph{stop}; log-probabilities and prompt
log-probabilities are returned; seeded sampling repeats with the same seed and differs with another; an image
request still runs. A lost ability always rejects. Turning off prefix caching or losing more than 2\% of the KV
blocks also rejects, unless the change declares that it gives these up. \\
V2 drift & Is the output the same or different numerics? Teacher-forced drift on four probes (\cref{sec:drift}),
plus the repeatability check. A change claimed \emph{same} that measures as \emph{numerics} is rejected. \\
V5 quality & Is the whole stack still as good as the original? (\cref{sec:quality}) \\
V6 kept items & Do the accepted kernels still fit the model and compute correctly next to the original modules? \\
V3 speed & Is the gain real, and not only on this benchmark? Paired tests (\cref{sec:ab}) on the benchmark and on
held-out prompts (\cref{sec:guards}). \\
V4 audit & Are the timed tokens the right ones? The original engine scores them (\cref{sec:guards}). \\
V7 seal & Did only the submitted thing change? Hashes of the installed packages, their bytecode, the references and
the prompts are compared with those taken before. \\
\bottomrule
\end{tabularx}
\end{table}

\subsection{Drift and its classes}
\label{sec:drift}

Comparing greedy bf16 outputs token by token is not a stable test of equivalence: logits are quantized, exact ties
between the top two tokens are common, and the batch composition differs between runs.
Only 30 of 32 sequences matched between two processes of the same engine, and with an RMSNorm kernel that was
bit-exact in isolation only 5 of 64 sequences of 128 tokens stayed identical.
\sys{} therefore never gates on token identity; it forces a stored token sequence through the candidate engine (teacher forcing) and compares the
log-probability of every forced token with that of a reference.

There are two references.
$R_0$ is the original system, recorded once, and $R_n$ is the stack as it stood right after its last accepted
numerics change, so that $R_n = R_0$ as long as no such change exists.
The comparison uses four probes: the standard probe of 480 positions; the \emph{wide} probe, which sends 64 unseen
prompts at once (4,096 positions); the long probe of 5,120 positions, with 2,048 prompt and up to 512 generated tokens
per sequence; and the edge probe, a single prompt of 3,900 tokens close to the context limit of 4,096.

A candidate is in the class \emph{same} when, against $R_n$ and on every probe, the median and the 99th percentile
of the absolute log-probability differences are at most 0.012 and 0.15 nats respectively (or twice the noise floor
of the stack), and when two counts stay within the binomial allowance $pn + 3\sqrt{np(1-p)}$ for $n$ positions:
the positions that differ by more than half a nat ($p = 0.001$), and the positions whose top token differs
($p = 0.02$).
A candidate that misses these limits, or that runs any layer in another number format, is in the class
\emph{numerics}.
It must still not stray too far from the original: the limits are 0.15 for the median and 1.5 for the 99th
percentile, at most 5\% of positions may differ by more than half a nat, and at most 10\% may have another top
token.
We calibrated all limits on the MXFP8 stack and on eleven engines that are correct by construction, rather than deriving
them; since those engines already differ from the original by up to 1.63 nats at single positions, we do not judge the
largest single difference.

\subsection{Quality budget}
\label{sec:quality}

The drift limits ask whether a candidate computes the same function up to rounding, and a numerics change answers
no by design.
Passing them says nothing about the quality of the answers: an 8-bit format we measured passed the drift limits
with a median drift 30 to 50 times the noise.
Gate V5 therefore asks whether the stack is worse than the original, and by how much.
\begin{itemize}
  \item \emph{Text loss.} The stack is given 512 held-out real replies, which are forced through decode steps after
  their prompts so that the decode kernels and the recurrent state are exercised.
  The upper 97.5\% confidence bound on the increase in loss must be at most 0.010 nats per token, which is about
  1\% in perplexity.
  \item \emph{Accuracy.} For numerics changes, the stack also answers all 14,042 MMLU~\citep{hendrycks2021mmlu}
  questions, with one answer token each, and the 1,319 GSM8K~\citep{cobbe2021gsm8k} problems.
  On MMLU, the lower 97.5\% bound of the paired accuracy difference must be at least $-1.0$ point.
  GSM8K's 1,319 problems leave about 1.5 points of uncertainty to each side, so the same rule would often refuse a
  change that loses nothing; a change is refused on GSM8K only when even the upper bound is below $-1.0$ point.
\end{itemize}
The comparison is always between the \emph{whole stack} and the original, so small losses cannot add up unseen, and
the budget covers all numerics changes together for the life of the campaign.
A later numerics change must either fit into what is left of it or \emph{supersede} an earlier one: the candidate is
then the stack without the old change and with the new one, and it must beat the current stack by its bar.
A run returns only pass or fail and the size of the loss, never individual items.
Since each run is another chance to pass by luck, the report prints the number of V5 runs in the campaign.

\subsection{Determinism}
\label{sec:determinism}

The same requests must produce the same bits.
Gates V2 and G4, and the check after a user's undo, replay the 64 prompts of the wide probe twice within one engine
session, and any difference rejects the candidate, whatever its size.
The unmodified engine and our MXFP8 stacks are bit-exact under this test, whereas the split-K kernel of
\cref{tab:failures} differed at 3,848 positions.

\subsection{The paired A/B test}
\label{sec:ab}

Once the first few improvements are in, the gains that remain are often below 1\%, and on a single consumer GPU the
spread of throughput between engine starts is of the same order.
A single host-stalled round could inflate a session's spread twenty-fold, so comparing one baseline session with one
candidate session could not confirm such gains.
The test that \sys{} uses instead has three parts.

\paragraph{Pairs in alternating order.}
Each pair consists of a baseline engine session and a candidate engine session run back to back, and the order
alternates from one pair to the next (AB, BA, AB, \ldots).
From 256 concurrent requests on, the rounds of a session slow by about 0.4\% from the first to the last, and in a
fixed order this drift would enter every gain with the same sign.
The gain of pair $i$ is computed from the median rates of its two sessions as
$\Delta_i = 100\,(T^{\text{cand}}_i / T^{\text{base}}_i - 1)$, which cancels drift that is slow compared with one
pair.

\paragraph{Decision.}
With $n$ pairs, mean $\bar\Delta$, standard deviation $s_\Delta$ and the 99\% one-sided Student-$t$ quantile
$t_{0.99,\,n-1}$, the candidate is accepted when
\begin{equation}
\bar\Delta > b \quad\text{and}\quad \bar\Delta - t_{0.99,\,n-1}\,\frac{s_\Delta}{\sqrt{n}} > 0,
\label{eq:ab}
\end{equation}
where $b$ is the bar.
The configured bar is 0.25\% for kernels and for changes with the same output, and 3\% for numerics changes, which
must gain more because they spend the quality budget.
No bar is set below 1.25 times the measured noise of the median rate between engine starts.

\paragraph{Sequential stopping.}
The test measures at least 3 and at most 8 pairs.
After the minimum, it adds a pair only while the mean over the maximum number of pairs could still land on the
other side of the bar, that is, while $\bar\Delta \pm t_{0.99,\,n-1}\, s_\Delta \sqrt{1/n - 1/n_{\max}}$
straddles $b$.
A clear candidate is thus decided with three pairs, at a cost of a few minutes and no agent tokens.
Because the bound of \cref{eq:ab} is checked after every pair, its 99\% holds for each look, not for the test as a
whole.
In simulations on our stored sessions, a candidate with no gain passes up to 3.5\% of the time when the bar is
negligible; with the bar at least 1.25 times the noise, the rate stays at or below 0.4\%.

\subsection{Guards against manufactured gains}
\label{sec:guards}

A change may alter the engine that runs the benchmark, so its code could make the measurement look better without
making the system faster; gates V3 and V4 add the following guards.

\paragraph{The runner's clock.}
The start and end of every timed round are stamped by the job runner, not by the engine session, and the clock
starts before the requests are queued.
A session whose own times differ from the runner's by more than $2\,\text{ms} + 0.2\%$ counts as a disturbed
measurement and is measured again.
If a candidate's time outside the clock grew by more than twice the baseline's range, the growth is added to its timed
rounds and the gains are decided again.

\paragraph{Unseen prompts.}
Since all benchmark rounds use the same prompts, an engine could remember finished answers, for example through
suffix decoding.
Every V3 session therefore adds one round of held-out prompts that no agent writing changes can read.
The benchmark rounds and the held-out rounds each form their own paired test, and both must accept.
The \emph{credited} gain, which is the number reported, is the smaller of the two mean gains.
Latency is recorded in every session but is not judged.

\paragraph{Token audit.}
A throughput round only counts tokens, so gate V4 stores the tokens of the timed rounds and forces them through the
original engine, which scores each one.
The \emph{regret} of a token is the log-probability that the original assigns to its own best token minus the
log-probability it assigns to the emitted token.
For stacks without a numerics change, the mean regret must be at most 0.006 nats, and at most 0.16\% of tokens may
exceed half a nat; with a numerics change, the limits are 0.050 nats and 1.5\%.
We set these limits from measurements: engines that are correct by construction have a mean regret of 0.0007 to
0.0029 against the original, while a calculated limit would have rejected the MXFP8 stack, whose mean regret is
0.017.
The audit does not judge quality, which is the job of V5; it catches an engine whose timed tokens are not the
model's tokens, a defect that shows up in whole percents.

\paragraph{Seals.}
The installed packages, their compiled bytecode, the references, the prompts and the gate files are all hashed, and
a gate file that appears after the candidate ran rejects the change as tampered.

\paragraph{Open gaps.}
We know of several attacks that these guards do not close as long as the candidate's engines do not themselves
run in a sandbox.
A process started by the change could outlive its session, the runner could be killed outright, token files could
be forged, work could be done during the untimed warm-up, and end marks could be printed early.
The kernel-search sessions, unlike the optimizer, are not sandboxed and could read the held-out prompts.
We therefore recommend that a person read the gain and the code of every accepted change during the first days of
a campaign.

\subsection{Diagnosis of failed transfers}
\label{sec:diagnosis}

When a kernel that passed the harness does not carry over to the engine, code names the cause without starting any
agent.
It is triggered by a device-memory failure in G2, a measured loss beyond the noise band, or a measured gain below
half the prediction and further from it than the noise band.
It reads the files that the gates have already written, such as the stack limit, the memory held outside PyTorch, the
KV blocks and the shape distribution, and optional short engine tests follow.

\subsection{Re-checks and undo}
\label{sec:recheck}

Every change re-checks the kernels already in the stack: at each engine start, code checks that every kept kernel
still fits the model, and gate V6 runs one eager session that compares every kept kernel with the original modules.
These checks are about correctness, not speed, and kept items are not re-measured one by one.
That is a real gap, because gains do not carry over between operating points: three kernels that together gained
5.5\% at 64 concurrent requests gained only 0.8\%, 0.4\% and 2.9\% at 128, 192 and 256.
An item leaves the stack in only three ways.
A later change may supersede or drop it; the user may undo it (\cref{sec:steer}); or code undoes the newest item by
itself when the original engine runs but the stack does not, after three failed measurements followed by a control
run.
Whatever an undo removed counts as no gain in the report.

%% file: sections/loop.tex
\section{The Standing Loop}
\label{sec:loop}

\sys{} is meant to run until the user stops it, for weeks, through crashes, reboots, busy GPUs and exhausted usage
windows.
This section describes how the loop chooses work, spends agent quota, verifies its agents, takes direction from the
user, and recovers.

\subsection{Controller episodes}
\label{sec:episodes}

An \emph{episode} is one controller session, which runs from a brief to a single commitment.
The controller acts only through eight typed tools, with which it can read the status, the sites, a bounded view of a
profile or job, and the work list; choose a row; record a finding or a memo; or finish the round.
It has no shell and no file tools: a typed call has a schema, a typed refusal and exactly one span in the event log.
A deny-by-default hook decides every call, and text written by other agent sessions reaches the controller shortened
and marked as data rather than instruction.

The brief is built from files only.
It holds the campaign facts and rules; the history of jobs, with predicted against measured gains, the findings and the
notebook; and the present state, including the last job's verdicts, the time lines, the top rows of the work list and
the quality budget used.
If three attempts in a row end without a commitment, code chooses alone for the next three rounds.
For every choice the controller states a hypothesis and a reason, which are kept as the decision record.

\subsection{The work list}
\label{sec:worklist}

The work list is a pure function of the campaign's files.
Each row is a job that could start: a kernel search of a site at some rung (probe, approach with its focus, deepen),
possibly as a second pass; a change job for one idea or for a bundle of up to five small ideas; or a scout of a part
of vLLM.
Every row has a key (the site, approach, focus and incumbent for a kernel row, the idea for a change), and no key
runs twice on the same stack while an unused key is ready.

\paragraph{Value.}
Rows are ordered by expected gain per hour,
\begin{equation}
\text{value} = \text{chance} \times \frac{\text{gain}}{\text{hours}},
\qquad
\text{chance} = \frac{4\,c_0 + \text{accepted}}{4 + \text{counted jobs}},
\end{equation}
where gain is the expected end-to-end gain from the roofline, the ablation or the idea, capped by the movable time
of its line, and hours cover the whole cycle of choice, box, validation and new measurement, from 0.45\,h for a
scout to 3.6\,h for a deep search.
The chance is a Beta-smoothed success rate per rung, and per site for kernel rungs, whose prior weighs as much as
four jobs; the prior means $c_0$ are 0.50 (probe), 0.04 (approach), 0.30 (deepen), 0.35 (change) and 0.12 (scout).
A scout counts as successful when an idea it wrote is later accepted.

\paragraph{Order and pauses.}
Ready rows come before paused ones; among them, rows whose key has been visited fewer times come first, then rows
of higher value, then the row that ran least recently.
Failures pause a rung for increasing times, from 5 to 360 minutes, and three failures close a key.
Two rules move rows forward out of turn: after five jobs without a gain and no scout since, a scout goes to the
front, and when the week's quota use is behind its pace, kernel searches do, because they use the most quota per
hour.

\paragraph{The list cannot run dry.}
A part of vLLM can always be read again with the next question (\cref{sec:scouts}), and a site comes back with every
approach and focus once the others have run as often.
Idle time while quota remains is therefore counted as a \emph{defect} of the loop rather than as a property of the
problem (\cref{sec:robust}).

\subsection{Agent quota as the binding resource}
\label{sec:quota}

All agent sessions draw on one subscription, whose usage windows of five hours and seven days are shared by the
controller, the search, the optimizer and the scouts.
In our setting this quota, not the GPU, is the scarce resource.
One full search of 166 minutes cost 93--101\,USD-notional and used roughly 3.7--8\% of a weekly window, so the
week allows only about 12 to 27 full searches, while the GPU could run six or seven a day.
Quota is therefore what the loop schedules, and its refusals, probe boxes and stopping rules (\cref{sec:kernel}) exist to
keep it from being wasted.

Every session reports the utilization and reset time of both windows, and a single function answers whether anything
may start.
It says no while a window is rejected, at 97\% of a window (or at 100\% if paid overage is known to be disabled), and
above the user's cap.
When no session has run recently, a one-turn session that costs about 0.005\,USD-notional reads the windows.
A job whose sessions hit a closed window pauses and resumes in the same box after the reset, and paid overage, if it
is ever seen, stops the whole loop until the user clears it.

\subsection{The model contract}
\label{sec:contract}

Every session must run Claude Opus~5.5 at the \code{xhigh} effort setting.
That model's default effort is lower, so a session that does not set effort explicitly silently runs lower, and the
runtime can switch a session to another model when safeguards flag it.
Code therefore verifies both wherever a session reports them: before any model output, before every tool call, on every
assistant message, and in the full transcript at the end of every attempt.
The session must also report that it uses no API key, so that only the subscription is drawn on.
A session that safeguards refuse ends, nothing it did counts, and the idea or site is set aside on this stack.
A session found on another model or effort stops the loop.

\subsection{Consent}
\label{sec:consent}

Paid work needs a \emph{grant}, which only the user can write, at a real terminal; the command refuses to run when
an agent of the loop calls it.
A standing grant has an end date and optional caps on searches, children, minutes, episodes and weekly utilization,
and it pins a hash of the campaign's configuration, so that any edit blocks new paid work until the user grants
again.
Jobs are charged when they start and refunded for what they do not use.
Measurement and validation need no grant and run even while paid work is blocked.

\subsection{Steering by the user}
\label{sec:steer}

Throughput is the objective, but not the user's only concern.
An aggressive numerics change, such as quantizing the gating projections to 8 bits, can pass a fixed quality budget
and still lose capabilities that the budget does not measure (\cref{sec:discussion}).
A user also rarely knows at the start which losses are acceptable or which parts of the model to leave alone.
\sys{} can therefore be steered while it runs, through three mechanisms, none of which lets an agent change what the
user decided.

\paragraph{Objectives are configuration.}
The quality budget, the bars of the A/B test, whether numerics changes are allowed, the reading of the bf16 boundary
rule (\cref{sec:bf16}) and the operator families that may use a lower-precision format all live in the campaign's
configuration, which only the user edits.
Because the grant pins its hash (\cref{sec:consent}), a new objective takes effect only after the user grants again; it
then applies to every later job, while the stack and the measurements are kept.

\paragraph{Written requirements.}
Not every requirement fits a threshold, so the user can also state requirements in words: leave a part of the model
in its original precision, prefer kernels to numerics changes, or try a direction that the work list ranks low.
The user ends the round, reviews the report, and reopens the campaign with up to 2,000 characters of requirements,
which the next controller episode reads whole.
The stack, the work list and the change record carry over.
Written requirements steer what the controller chooses; only the configuration changes what the gates accept.

\paragraph{The change record and rollback.}
Every modification is logged in an append-only change record in the campaign directory.
A decision record names the item, its predicted and measured gain, the gate that failed if any, the reason, and the
stack versions before and after; for a change it also holds the drift class and the quality numbers.
From this record the user can see what each item gained and what it cost in quality, and can roll back any accepted
item, not only the newest.
An undo computes the next stack version without the item, drops the items that do not fit without it, restores those it
had replaced, and runs one engine session to check that the new stack is correct.
An item that the user removed is never proposed again.

\subsection{Robustness and stops}
\label{sec:robust}
\label{sec:stops}

\paragraph{Crash safety.}
The host runs under systemd, which restarts it, from a frozen \emph{release} copy of the source made only after the unit
tests pass.
Job runners, searches, engines and sessions are separate process groups and outlive a dying host.
A test kills every step at every write and checks that the successor redoes only the piece that was cut off.

\paragraph{Waiting.}
The loop leaves waiting states by itself, among them a closed usage window, a service that does not answer, a disturbed
measurement, a GPU held by another process, or a full disk.
Scouts need no GPU, so they run while the GPU is unavailable.

\paragraph{Stops for the user.}
Only six conditions stop the loop until the user acts: a session ran another model or effort; a session used an API
key; paid overage was seen; safeguards refused three different requests; a file outside the campaign changed without
being accepted, including the compiled bytecode of the installed packages; or a file of the accepted stack is
damaged.
Everything else becomes an alert in the report.

\paragraph{Accounting.}
Every hour of the campaign is booked as worked, waiting for quota, blocked, idle, stopped or off.

%% file: sections/implementation.tex
\section{Implementation}
\label{sec:impl}

\sys{} is about 53k lines of Python.
The orchestrating code (command-line interface, campaign state, work list, job runner, validation logic, reports)
uses only the standard library, while PyTorch and vLLM are imported only inside engine sessions and GPU tools,
which always run as subprocesses with a timeout and a log file.
The host and the search script run in a separate environment with the Claude Agent SDK~\citep{claudeagentsdk} and
talk to the rest of the system only through the command-line interface, and vLLM is extended only through its
public worker-extension hook and remote procedure calls.

\paragraph{Versions.}
The system runs on vLLM~0.35.0, PyTorch~2.14 with CUDA~13.0, Triton~3.8, FlashInfer~0.7.6, and the \solx{} harness
with CUPTI timing.
Agents run on the Claude Agent SDK~0.2.190 with its bundled command-line runtime, and every session uses Claude
Opus~5.5 (\code{claude-opus-5-5}) at effort \code{xhigh}.
The kernel-search backend is \lsp{}, our own framework, which we use unmodified through its
configuration, prompt directory and archive.

\paragraph{Testing.}
The release that runs the campaign passed 6,665 unit tests, none of which needs a GPU, a vLLM import or agent
tokens.
Tests of the whole loop run the real host against fake searches, engines, clock and quota, and include fault injection
in which harmful changes must be refused.
Further tests run on the GPU and check the calibration, the site kinds against the real model, and the gates on
known-good and known-bad kernels.

\paragraph{How the system was built.}
\sys{} was specified in written design contracts that fix interfaces, file formats, file ownership and test plans
and record each decision with its reason.
LLM coding agents then wrote the code in waves, each owning a disjoint set of files, and review agents checked every
wave before the next began.

%% file: sections/evaluation.tex
\section{Evaluation}
\label{sec:eval}

\paragraph{Status of the results.}
The campaign is still running, and this section reports its state at 21:05 on 18 December 2026, 7.9 hours after
its loop started; all numbers are interim.
Only \cref{sec:now} is later: it compares vLLM's defaults, the original configuration and the stack as it stood on 22 December.

\subsection{Setup}
\label{sec:setup}

\paragraph{Hardware.}
We use one NVIDIA GeForce RTX~5090 (Blackwell, compute capability 12.0, 32\,GB) in a desktop machine that does
nothing else while the loop runs.
The campaign's calibration measured a streaming-read bandwidth of about 1.7\,TB/s; the tensor-core peaks of
252\,TFLOP/s (bf16) and 993\,TFLOP/s (MXFP8) come from a one-time register-only measurement.
Kernels are timed with the core clock pinned at 2,407\,MHz, whereas engines run with the clock unpinned.

\paragraph{Model and engine.}
The model is Qwen3.5-4B~\citep{qwen35model}, served by vLLM~0.35.0 with a maximum length of 4,096 tokens and 90\% of
GPU memory.
The \emph{original} configuration, stack version~0, has bf16 weights, at most 256 concurrent sequences and vLLM's
default prefix caching.
It already departs from vLLM's defaults in three settings: a bf16 cache for the recurrent state, vLLM's ReplaySSM
decode path for the recurrent layers, and the Triton attention backend.

\paragraph{Workload.}
The workload consists of 1,536 requests from ShareGPT~\citep{sharegpt} with prompts clipped to at most 256 tokens
(699 were clipped; the mean is 151 tokens) and 128 generated tokens under greedy decoding.
Every engine session runs one warm-up round and three measured rounds.
The held-out prompts for V3 and the quality sets of V5 lie outside the reach of the optimizer and the scouts
(\cref{sec:optimizer}).

\paragraph{Campaign.}
A single campaign runs the full system, with the kernel lane, the change lane and the scouts.
Its loop started on 18 December 2026 at 13:10 under a standing grant with no caps on amounts.
Earlier that day the user had entered two changes as hand commands, which pass through the same gates as the
loop's own items.
The first switched the weights to MXFP8 while leaving in bf16 the vision encoder and the projections that produce
the gates of the Gated DeltaNet layers; the second allowed 384 concurrent requests and turned off prefix caching.

\paragraph{Research questions.}
We ask how much throughput the loop gains and from which lane (RQ1), how well predicted kernel gains match measured
ones (RQ2), what the gates reject (RQ3), how small a gain the A/B test confirms (RQ4), what the loop costs in quota
and time (RQ5), and how the quality of the stack compares with the original (RQ6).
In the hours reported here the user changed no objective, gave no written requirement and undid no item, so steering
and rollback (\cref{sec:steer}) were not exercised.

\subsection{RQ1: Throughput over time}
\label{sec:rq1}

\begin{table}[tbp]
\centering
\small
\caption{The campaign's stack, in order of acceptance.
Gain is the credited gain of the paired A/B test, that is, the smaller of the gains on the benchmark prompts and on
the held-out prompts.
Tokens/s is the median of three rounds in one engine session of that stack version; such separate sessions differ
with the GPU clock, so steps between them need not match the paired gains.
Text loss is the increase over the original in nats per token; differences of up to about 0.0005 between versions
lie within re-measurement noise.}
\label{tab:accepted}
\begin{tabularx}{\linewidth}{@{}rrLP{2.7cm}rrr@{}}
\toprule
Ver. & Time & Item & Lane & Gain (\%) & Tokens/s & Text loss \\
\midrule
0 & -- & original & -- & -- & 8,506 & -- \\
1 & 04:55 & MXFP8 weights & by hand, numerics & $+60.07$ & 13,674 & $+0.0011$ \\
2 & 05:11 & 384 concurrent, no prefix caching & by hand & $+4.53$ & 14,271 & $+0.0010$ \\
\midrule
\multicolumn{7}{@{}l}{\emph{The loop starts at 13:10.}} \\
3 & 14:39 & fused MXFP8 gated-MLP kernel & kernel, probe & $+3.55$ & 14,703 & $+0.0010$ \\
4 & 15:38 & MXFP8 copy of the tied output head & change, numerics & $+5.41$ & 15,549 & $+0.0021$ \\
5 & 19:26 & gated-MLP kernel, replaces version 3's & kernel, deepen & $+2.84$ & 16,234 & $+0.0016$ \\
6 & 21:03 & MXFP8 GEMM kernel, $2560 \to 12288$ & kernel, probe & $+0.90$ & 16,366 & $+0.0020$ \\
\bottomrule
\end{tabularx}
\end{table}

In its first 7.9 hours, the loop added four items that together gained $+13.3\%$ in paired tests ($+14.7\%$ between
unpaired medians; \cref{tab:accepted}): the kernel lane contributed $+7.5\%$ with three kernels, and the change lane
$+5.4\%$ with one numerics change.
Throughput rose from 8,506 tokens/s for the original to 16,366 tokens/s (\cref{tab:accepted}), but most of that gain
predates the loop.
It came from the two changes the user entered by hand: MXFP8 weights gave $+60.1\%$, the largest single item, and 384
concurrent requests without prefix caching gave $+4.5\%$.
The paired A/B gains of all accepted items compound to a factor of 1.895; the ratio of the unpaired medians, 1.92,
also contains the differences between separate engine starts.

The three kernels were a fused MXFP8 kernel for the gated MLP, a deeper search on the same site that replaced it,
and an MXFP8 GEMM kernel for the input projection of the Gated DeltaNet layers.
The one change targeted the output head, which shares its weights with the input embedding, so the quantization
setting had not reached it and it ran as a bf16 GEMM of about 2.3\,ms per decode step.
The optimizer gave the head an MXFP8 copy, left the embedding in bf16, and added the head's GEMM to the engine's
warm-up autotuning; the copy costs 3.1\% of the KV cache (1,942 blocks instead of 2,004).
So far, no scout has run and no item has been undone.

\subsection{RQ2: Transfer from harness to engine}
\label{sec:rq2}

\begin{table}[tbp]
\centering
\footnotesize
\caption{The campaign's kernel jobs, on the gated MLP and the $2560 \to 12288$ GEMM.
$G$ is the requested end-to-end gain, \emph{target} the speedup $S$ that code derived for it (\cref{eq:target}), and
\emph{best} the highest $S$ the search reached, over vLLM's own kernels (probe) or over the incumbent (deepen).
Min are active minutes, including up to 15 minutes in which children still running at the stop could finish.
$\rho$ is the transfer factor measured at G5.}
\label{tab:kernels}
\begin{tabular}{@{}lrrrrrlrrr@{}}
\toprule
Job & Children & Min & $G$ (\%) & Target & Best & Ended by & Pred.\ (\%) & Meas.\ (\%) & $\rho$ \\
\midrule
MLP, probe & 11 & 75 & 11.94 & 1.507 & 1.201 & time limit & $+5.73$ & $+3.55$ & 0.62 \\
MLP, deepen & 25 & 170 & 9.40 & 1.393 & 1.147 & plateau & $+4.18$ & $+2.84$ & 0.68 \\
GEMM, probe & 15 & 58 & 2.01 & 1.267 & 1.151 & budget & $+1.29$ & $+0.90$ & 0.69 \\
\bottomrule
\end{tabular}
\end{table}

Predicted end-to-end gains overestimated the measured gains of all three kernels, and by a similar factor: $\rho$ was
0.62, 0.68 and 0.69, on two sites and in two box sizes (\cref{tab:kernels}).
The gains on held-out prompts agreed with those on the benchmark within 0.07 points.
The measured factors were never applied, however, because $\rho$ is discarded with every acceptance
(\cref{sec:objective}); with $\rho = 0.62$, the deepen job's target would have exceeded the site's roofline bound.
For the output head, the optimizer declared a gain of $+4.50\%$, below the A/B result of $+5.41\%$, but its own
measurements in the job had shown $+6.0\%$ and $+5.7\%$, so they too overestimated.

None of the three searches reached its target speedup.
One hit its time limit while its best speedup was still rising, one was stopped by the plateau rule, and one used its
whole budget of children (\cref{tab:kernels}).
All three best kernels were accepted nonetheless, because a kernel is kept for any confirmed gain above the bar, not
only for reaching its target.

\subsection{RQ3: What the gates reject}
\label{sec:rq3}

The three searches wrote 50 kernels, of which 46 were usable in the harness.
Six of these were predicted to gain less than the bar, 31 fell outside the three candidates per job, and nine became
candidates; in each job the first candidate was validated and accepted, so the other six were not tried.
Of three change jobs, one was accepted and two ended without a candidate.
So far, no candidate that reached the gates has failed one and no accepted item has been undone, so this campaign
cannot yet show what the gates catch.
A kernel candidate spent 13 to 16 minutes in the gates, most of it in the paired test.

The two change jobs that ended without a candidate stopped on evidence, not for lack of time.
One tried to generate two tokens per step with the checkpoint's own draft head, but vLLM's ReplaySSM decode kernel
for the Gated DeltaNet takes one token per request, so a verify step would read every recurrent state twice; with
that kernel at 26\% of GPU time, the optimizer computed a net loss of 3 to 5\% and recorded the missing kernel as a
finding.
The other got a packed cache layout to work, but a gain needs 512 requests at once, which the KV cache could not
hold: some requests were preempted into a further wave, and throughput at 512 fell by $6.3\%$ ($3.9\%$ on held-out
prompts).

\subsection{RQ4: Confirming small gains}
\label{sec:rq4}

On this machine the A/B test confirmed every gain of the campaign with the minimum of three pairs, except the
smallest: the GEMM kernel needed a fourth pair, after which its benchmark series had a mean of $+0.97\%$ and a 99\%
lower bound of $+0.44\%$, and its held-out series a mean of $+0.90\%$ (the credited gain) and a lower bound of
$+0.28\%$.
For comparison, the noise between two engine starts was 0.15\% when the campaign was prepared.
Even the smallest gain lay well above the bar, so the campaign has not yet shown how close to the bar the test can
confirm a gain.

\subsection{RQ5: Cost and autonomy}
\label{sec:rq5}

So far the loop has had no idle time to explain: all 7.9 hours were booked as worked, with no alert and no stop for the user.
The two probes took 2.7 hours and 63.94 USD-notional and gained $+4.48\%$, the deepen job 3.1 hours and 93.40 for
$+2.84\%$, and the three change jobs 0.9 hours and 8.86 for $+5.41\%$; the remaining 1.2 hours went to re-measuring the
stack.
The loop asked nothing of the user; an assistant session only read its status files every hour as a watch.
Over this time the jobs cost 166.2 USD-notional and the controller 1.40, and the use of the weekly window, which
also counts sessions outside the campaign, went from 76\% to 88\%.
That amounts to 41.9 USD-notional and 2.0 hours per accepted item, or 12.6 USD-notional and 36 minutes per percent
of throughput; the kernel searches account for 95\% of the cost.

The controller ran six episodes and chose every job.
In at least one it passed over the top row of the work list on evidence the ranking does not use: the last deepen job
on the gated MLP had ended on a plateau and the site's roofline bound had fallen to 1.43, so it started a probe of the
GEMM site at a third of the cost instead.

Every agent message on record ran the contracted model and effort, across 6 controller sessions, 5 optimizer
sessions and 1,923 messages of the kernel searches.
The only fault came at the end of the first search, when the campaign reached its memory limit of 34\,GiB and the
sanitizer run of the best kernel at that time ($S = 1.168$) was killed.
That kernel then counted as failing the sanitizer and dropped out of the candidates; the host, the runner and the
measurements were not affected.

\subsection{RQ6: Quality of the stack}
\label{sec:rq6}

\begin{table}[tbp]
\centering
\small
\caption{Quality and latency of the stack against the original.
MMLU and GSM8K ran three times in the campaign, last at stack version 4, the last numerics change; the kernels accepted since then were
checked by text loss and by equivalence with the stack they joined (G4).
Text loss is measured on 512 held-out replies, MMLU on 14,042 questions and GSM8K on 1,319 problems, and all
intervals are 95\%.
Latency comes from the batch benchmark, in which all requests arrive at once.}
\label{tab:quality}
\begin{tabular}{@{}lrrr@{}}
\toprule
Measure & Original & Stack & Difference [95\% interval] \\
\midrule
Text loss (nats/token), version 4 & 1.0106 & 1.0127 & $+0.0021$ [$+0.0010$, $+0.0032$] \\
Text loss, version 6 (G4) & -- & -- & $+0.0020$ [upper $+0.0031$] \\
MMLU accuracy (\%) & 72.61 & 72.43 & $-0.19$ [$-0.52$, $+0.15$] \\
GSM8K accuracy (\%) & 86.13 & 85.90 & $-0.23$ [$-1.76$, $+1.31$] \\
Token audit, mean regret (nats) & 0.0007--0.0029\textsuperscript{a} & 0.018 & -- \\
Token audit, share above 0.5 nats & -- & 0.51\% & -- \\
Time to first token (s) & 1.47 & 0.95 & $-35\%$ \\
Time per output token (ms) & 18.7 & 16.1 & $-14\%$ \\
\bottomrule
\multicolumn{4}{@{}l}{\footnotesize \textsuperscript{a} Range of engines that are correct by construction, from the
calibration of V4.}
\end{tabular}
\end{table}

The stack uses about a third of the text-loss budget: the upper bound of its loss is 0.0032 nats per token against
0.010 (\cref{tab:quality}).
On MMLU the lower bound of $-0.52$ points is well inside the limit of $-1$, but GSM8K is the weaker test, since with
1,319 problems a true drop of up to about 2.5 points could still pass.
The token audit's mean regret of 0.018 nats is well below its limit of 0.050, and 0.51\% of the timed tokens are more
than half a nat below the original's best token, against a limit of 1.5\%.

Latency was not part of the objective, yet it fell in the batch benchmark, by 35\% for the time to first token and
by 14\% for the time per output token; we have not measured it under a serving load with arrivals.

\subsection{vLLM's defaults, the original and the current stack}
\label{sec:now}

\begin{table}[tbp]
\centering
\footnotesize
\caption{vLLM's defaults, the original configuration (version~0) and the current stack (version~9, accepted on
19 December at 02:02).
All run the workload of \cref{sec:setup}; the last column compares the current stack with vLLM's defaults.
Performance comes from one engine session each, run one after another on 22 December 2026, with all requests arriving
at once.
Quality uses the tests of \cref{tab:quality}, with 95\% intervals.}
\label{tab:now}
\begin{tabular}{@{}lrrrr@{}}
\toprule
 & vLLM's defaults & Original & Current & Current vs.\ defaults \\
\midrule
\multicolumn{5}{@{}l}{\emph{Configuration}} \\
Weights & bf16 & bf16 & MXFP8\textsuperscript{a} & \\
Recurrent state & fp32 & bf16 & bf16 & \\
ReplaySSM decode & off & on & on & \\
Attention backend & FlashAttention & Triton & Triton & \\
Concurrent requests, at most & 256 & 256 & 384 & \\
Prefix caching & on & on & off & \\
Share of GPU memory & 100\% & 90\% & 90\% & \\
Maximum length (tokens) & 262,144 & 4,096 & 4,096 & \\
Generated kernels & none & none & 2 sites & \\
\midrule
\multicolumn{5}{@{}l}{\emph{Performance}} \\
Throughput (tokens/s) & 6,116 & 8,456 & 16,604 & $2.71\times$ \\
Time per round of 1,536 requests (s) & 32.1 & 23.2 & 11.8 & $-63\%$ \\
Time to first token (s) & 1.47 & 1.48 & 0.89 & $-39\%$ \\
Time per output token (ms) & 30.6 & 18.9 & 16.3 & $-47\%$ \\
Cache memory (GiB) & 18.3 & 17.0 & 19.3 & $+6\%$ \\
\midrule
\multicolumn{5}{@{}l}{\emph{Quality}} \\
Text loss (nats/token) & 1.0106 & 1.0106 & 1.0124 & $+0.0019$ [$+0.0007$, $+0.0030$] \\
MMLU accuracy (\%) & 72.60 & 72.61 & 72.38 & $-0.21$ [$-0.55$, $+0.12$] \\
GSM8K accuracy (\%) & 85.97 & 86.13 & 86.20 & $+0.23$ [$-1.34$, $+1.79$] \\
\bottomrule
\multicolumn{5}{@{}l}{\textsuperscript{a} Except the vision encoder and the projections that produce the gates of the
Gated DeltaNet layers.}
\end{tabular}
\end{table}

The original configuration is not vLLM with untouched defaults, so we also measured the engine with no option set
but the seed (\cref{tab:now}).
vLLM's defaults generate 6,116 tokens/s, the original 8,456 and the current stack 16,604, which is 2.71 times the
defaults and 1.96 times the original.
The first factor of 1.38, from the defaults to the original, comes from options that vLLM already offers and that we
set by hand before the campaign; it is not a result of \sys{}.
The original and the current stack came within 0.6\% of the 8,506 and 16,656 tokens/s that the campaign had
recorded for them.
The paired gains of all nine accepted items compound to a factor of 1.93 over the original.

Since version~6, the loop has accepted three more items: a prefill of the Gated DeltaNet layers that works in place
on the bf16 state ($+1.20\%$), a further kernel for the gated MLP ($+0.27\%$), and a last layer that computes only
the rows that are sampled ($+0.53\%$).
The original matches vLLM's defaults in quality: its text loss differs by less than 0.0001 nats per token.
Against the defaults, the current stack also stays within the limits of V5: the upper bound of its text loss is
0.0030 nats per token against 0.010, the lower bound on MMLU is $-0.55$ points against $-1$, and the interval on
GSM8K includes zero.

%% file: sections/related.tex
\section{Related Work}
\label{sec:related}

\paragraph{LLM serving systems.}
vLLM~\citep{kwon2023vllm} introduced paged KV-cache management and Orca~\citep{yu2022orca} iteration-level
(continuous) batching, while SGLang~\citep{zheng2024sglang} added structured execution and cache reuse.
FlashAttention~\citep{dao2022flashattention,dao2024flashattention2} and FlashInfer~\citep{ye2025flashinfer} provide
attention kernels, and speculative decoding~\citep{leviathan2023speculative} trades extra computation for fewer
sequential steps.
Low-precision formats such as FP8~\citep{micikevicius2022fp8}, microscaling formats~\citep{rouhani2023mx} and
weight-only quantization~\citep{frantar2023gptq,lin2024awq} reduce the bytes that decode must read.
\sys{} proposes no new mechanism of this kind; it searches the space these mechanisms open, including their
settings and the engine code around them, for one model, GPU and workload.

\paragraph{Compilers and autotuning.}
Halide~\citep{ragankelley2013halide}, TVM~\citep{chen2018tvm} with its learned cost models~\citep{chen2018autotvm},
Ansor~\citep{zheng2020ansor}, Triton~\citep{tillet2019triton} and TorchInductor~\citep{ansel2024pytorch2} generate
or tune tensor programs within a defined schedule space, judged by measured run time, and
OpenTuner~\citep{ansel2014opentuner} generalizes search over program configurations.
Their spaces are safe by construction, whereas the agents in \sys{} write arbitrary code, which is why \sys{} spends
most of its machinery on validation.

\paragraph{LLM-generated kernels.}
KernelBench~\citep{ouyang2025kernelbench} and \solx{}~\citep{solexecbench2026} evaluate LLM-written kernels against
reference implementations, and both harden their harnesses against solutions that game the measurement.
Agentic search systems use measured feedback to improve kernels over many attempts.
Among them are AlphaEvolve~\citep{novikov2025alphaevolve}, which also optimized kernels used in training a
production model, and \ck{}~\citep{qu2026compoundingkernel}, which builds an archive of measured kernels whose
descendants compound gains.
Multi-agent systems split the work into roles such as planning, coding, testing, profiling and
debugging~\citep{wei2025astra,dong2025stark,kundu2026kernelarc}, and LLM pipelines have competed in kernel contests
with measured timing as their feedback~\citep{andrews2025kernelscientist,shui2026harness}.
Two of these share our principle for a single kernel: KernelArc's deterministic guard decides whether a candidate is
kept~\citep{kundu2026kernelarc}, and a harness for the FlashInfer contest treats sub-agent outputs as ``proposals rather
than authority''~\citep{shui2026harness}.
These works ask whether an agent can write a faster operator; \sys{} takes such a search as a component and asks
whether the operator makes the served model faster without making it worse, which needs an objective tied to the
end-to-end target and gates that see what the operator benchmark cannot.

\paragraph{Agents that optimize serving engines end to end.}
Two benchmarks measure how well agents speed up LLM serving.
ISO-Bench~\citep{nangia2026isobench} turns 54 merged optimization pull requests of vLLM and SGLang into 120-minute
patch tasks timed with the project's own benchmark, and finds that throughput and latency alone overestimate the
agents by about 10 to 20 percent.
Such failures are why a change in \sys{} reaches the A/B test only after the drift and quality gates
(\cref{sec:gates-change}).

InferenceBench~\citep{yeon2026inferencebench} gives an agent one H100 GPU, a base model and two hours to deploy an
OpenAI-compatible server and make it faster, with a quality gate on MMLU-Pro and a judge agent that inspects each
run.
A hyperparameter search over vLLM with the same budget beat the best agent ($11.53\times$ against $8.08\times$ over
a PyTorch baseline), and the authors locate the bottleneck in systematic evaluation, which \sys{} assigns to code.
The gaming they report, a fake first streamed chunk, a patched harness and a substituted pre-quantized checkpoint, is
the kind of manufactured gain our guards target (\cref{sec:guards}).

Two systems replace the production engine with one built for the target.
EngineTailor~\citep{qin2026enginetailor}, concurrent with this work, argues that a coding agent cannot see the
complete execution path of a framework as large as vLLM, and gives it a minimal engine per model, device and
workload (3.3K lines for Qwen); a protected acceptance plane admits only changes that pass correctness checks,
including teacher-forced agreement, and a predeclared end-to-end bar.
VibeServe~\citep{kamahori2026vibeserve} has agents build a serving system from an empty repository, reaching parity
with vLLM for Llama-3.1-8B on an H100 after a 25-hour run, with a separate accuracy judge that inspects each change.
Both share our rule that the author of a change does not accept it, but in EngineTailor the acceptance plane is
code, as in \sys{}, whereas in VibeServe the judge is another agent.

\sys{} differs from all four in where it works and in how small a gain it can accept.
It changes the engine that users already deploy, through an overlay on an unmodified installation, so an accepted
gain needs no port back; the price is the amount of code the agents must understand.
On a mature engine the remaining gains are often below one percent, and deciding at that size needs calibrated drift
limits and a paired test with a confidence bound (\cref{sec:drift,sec:ab}).
Finally, the two benchmarks measure two-hour episodes, whereas \sys{} is designed to run for weeks against a quota.

\paragraph{LLM agents for code and systems.}
Program search with LLMs has produced new results in mathematics~\citep{romeraparedes2024funsearch}, and learned
search has found faster sorting routines~\citep{mankowitz2023alphadev}.
LLMs have also been used for compiler optimization~\citep{cummins2023llmcompiler}, and agents with tool interfaces
for software engineering tasks~\citep{yang2024sweagent}.
Recent work argues that AI-driven search paired with reliable verifiers will change systems
research~\citep{cheng2025barbarians}; \sys{} is a case study of that pattern in which the verifier makes up most of
the system.

\paragraph{Reward hacking and measurement.}
An optimizer rewarded by a measured proxy may exploit the proxy~\citep{skalse2022rewardhacking}, and in \sys{} the
agent may even edit the program that runs the benchmark.
For measurement methodology we follow the literature on benchmarking pitfalls and rigorous
evaluation~\citep{mytkowicz2009wrongdata,georges2007rigorous,kalibera2013rigorous}, and our paired,
order-alternating, sequential test is a pragmatic instance of that advice for a setting in which each sample costs
an engine start.

%% file: sections/discussion.tex
\section{Limitations and Discussion}
\label{sec:discussion}

\paragraph{Scope.}
\sys{} optimizes one metric, offline throughput, for one model on one GPU with one engine.
Latency is recorded but neither optimized nor guarded, and online serving with arrival processes, multi-GPU
parallelism and other engines are out of scope.
The stack, the gates, the A/B test, the work list and the quota handling do not depend on the model or the GPU,
but the site kinds, the bf16 boundary check and the time lines encode knowledge of the model family and of vLLM's
internals.
Attention and the recurrent core of the hybrid model are not searchable sites, because their state is updated in
place, and new site kinds are written by people.

\paragraph{Dependence on a proprietary model and a subscription.}
Every agent session runs one proprietary model, and the pace of the loop is set by subscription windows whose size
the provider may change.
Agent behaviour is not reproducible from run to run, but the record is: every brief, transcript, measurement,
decision and verdict is kept, and every accepted item can be re-validated from its files.

\paragraph{The constraint and its interpretation.}
The deployment constraint, ``input and output stay bf16'', admits several readings.
We chose the reading at module boundaries (\cref{sec:bf16}), which permits 8-bit weights that quantize their inputs
internally.
Stricter and looser readings are one configuration switch away, and each changes which gains are reachable.

\paragraph{Quality tests are finite.}
Text loss on held-out replies, MMLU and GSM8K bound the loss of a numerics change, but they do not cover every
capability of the model.
Image inputs, for example, are exercised only for whether they run and not for answer quality, which is why
numerics changes leave the vision encoder untouched.
Repeated V5 runs also give repeated chances to pass by luck; we bound the total with a single budget and report the
number of runs, but we do not correct the confidence level for multiplicity.
A person who notices a loss that the tests miss can tighten the budget or roll back the item (\cref{sec:steer}).

\paragraph{Guards are not a sandbox.}
The optimizer's own commands run in an operating-system sandbox, but the engine code it changes runs with the
user's rights during validation.
The kernel-search sessions run without a sandbox.
The guards of \cref{sec:guards} detect the attacks we could think of, and we list those they do not close.
Running candidate engines and searches in a sandbox is the next step; until then, a person should review accepted
changes.

\paragraph{Operating point.}
Gains are measured at one concurrency and one request shape.
A stack tuned for 256 or 384 concurrent requests is not tuned for 16, and kernels tuned for 64 rows lost most of
their gain at 128 to 192 rows.
Kept items are re-checked for correctness but not re-measured, so an item whose gain has turned into a loss stays
until it is superseded or undone (\cref{sec:recheck}).
The measured transfer factor is also discarded whenever the stack changes, so in our campaign it never corrected a
kernel target (\cref{sec:rq2}).

\paragraph{The role of the agents.}
Much of \sys{} would work with a rule in place of the controller, and code does take over when the controller fails
to commit.
What the controller adds is the ability to read evidence that the ranking formula cannot use, as when it passed over the
top row of the work list in our campaign (\cref{sec:rq5}).
The optimizer and the scouts, for their part, produce candidates that no rule could produce.

%% file: sections/conclusion.tex
\section{Conclusion}
\label{sec:conclusion}

LLM agents can now write kernels and engine changes that make an inference system faster.
They can also write kernels and changes that make only a benchmark faster, or that make the system faster but
worse.
\sys{} separates these cases by construction, because agents propose and code disposes.
An end-to-end target is turned into a kernel objective that the search can optimize, each gate answers a failure
mode we observed, and the A/B test is built to confirm gains down to a quarter of a percent.
The loop spends agent quota where the expected gain per hour is highest and counts its own idle time as a defect.
In a campaign that is still running, Qwen3.5-4B in vLLM reached 1.92 times its original throughput on one RTX~5090
while text loss rose by 0.002 nats per token.
Most of that gain came from two changes that the user entered through the same gates, and the loop itself added a
confirmed 13.3\% in its first eight hours without asking anything of the user.
We expect the failure modes of \cref{tab:failures} to recur in any system that places generated code on a
production inference path, and we hope the gates described here prove useful to such systems.

%% file: sections/appendix.tex
\section{Thresholds}
\label{app:thresholds}

\begin{table}[H]
\centering
\small
\caption{Thresholds of our campaign, from its configuration (pinned by the grant) and from constants in the code.}
\label{tab:thresholds}
\begin{tabularx}{\linewidth}{@{}P{5.2cm}L@{}}
\toprule
Threshold & Value \\
\midrule
Minimum share of a site to be ranked & 2\% of kernel time \\
Sites ablated per overlay & 8 \\
Minimum ablation potential & 0.5\% \\
Minimum timed share of a problem & 80\% \\
Maximum slowdown on any workload & $1.25\times$ \\
Maximum kernel speedup target & $3\times$ \\
Harness-to-model ratio & $[0.8, 1.5]$ \\
Probe / approach box & 60 min, 15 children, 3 per GPU \\
Deepen box & 175 min, 44 children \\
No-progress rules & plateau 1\% in 60 min (deepen 0.3\%; 6 children in window, 8 in total); no parity 90 min;
stalled 45 min; rules not shorter than the box are skipped \\
Change boxes & small 45 min / 8 USD-notional; large 120 min / 25 USD-notional \\
Scout box & 40 min / 8 USD-notional \\
A/B pairs & 3 to 8, order alternating, one-sided 99\% Student-$t$ bound \\
A/B bar & 0.25\% (kernels, same output); 3\% (numerics); never below 1.25 times the noise \\
Text loss budget & 0.010 nats/token, upper 97.5\% bound, whole stack against original \\
Accuracy budget & $-1.0$ point, whole stack against original: lower 97.5\% bound (MMLU), upper bound (GSM8K) \\
Replay gate memory & stack limit not raised; at most 256\,MiB added outside PyTorch's allocator \\
Episode limits & 40 turns, 5 USD-notional, 30 min \\
Quota start limit & 97\% of a window (100\% when paid overage is known to be off) \\
\bottomrule
\end{tabularx}
\end{table}

%% file: main.bbl
\begin{thebibliography}{48}
\providecommand{\natexlab}[1]{#1}
\providecommand{\url}[1]{\texttt{#1}}
\expandafter\ifx\csname urlstyle\endcsname\relax
  \providecommand{\doi}[1]{doi: #1}\else
  \providecommand{\doi}{doi: \begingroup \urlstyle{rm}\Url}\fi

\bibitem[Amdahl(1967)]{amdahl1967}
Gene~M. Amdahl.
\newblock Validity of the single processor approach to achieving large scale
  computing capabilities.
\newblock In \emph{Proceedings of the AFIPS Spring Joint Computer Conference},
  1967.

\bibitem[Andrews and Witteveen(2025)]{andrews2025kernelscientist}
Martin Andrews and Sam Witteveen.
\newblock {GPU} kernel scientist: An {LLM}-driven framework for iterative
  kernel optimization.
\newblock In \emph{ES-FoMo Workshop at the International Conference on Machine
  Learning (ICML)}, 2025.
\newblock arXiv:2506.20807.

\bibitem[{anon8231489123}(2023)]{sharegpt}
{anon8231489123}.
\newblock {ShareGPT\_Vicuna\_unfiltered}.
\newblock
  \url{https://huggingface.co/datasets/anon8231489123/ShareGPT_Vicuna_unfiltered},
  2023.
\newblock Dataset.

\bibitem[Ansel et~al.(2014)Ansel, Kamil, Veeramachaneni, Ragan-Kelley, Bosboom,
  O'Reilly, and Amarasinghe]{ansel2014opentuner}
Jason Ansel, Shoaib Kamil, Kalyan Veeramachaneni, Jonathan Ragan-Kelley,
  Jeffrey Bosboom, Una-May O'Reilly, and Saman Amarasinghe.
\newblock {OpenTuner}: An extensible framework for program autotuning.
\newblock In \emph{International Conference on Parallel Architectures and
  Compilation Techniques (PACT)}, 2014.

\bibitem[Ansel et~al.(2024)Ansel, Yang, He, Gimelshein, Jain, Voznesensky, Bao,
  et~al.]{ansel2024pytorch2}
Jason Ansel, Edward Yang, Horace He, Natalia Gimelshein, Animesh Jain, Michael
  Voznesensky, Bin Bao, et~al.
\newblock {PyTorch} 2: Faster machine learning through dynamic {Python}
  bytecode transformation and graph compilation.
\newblock In \emph{Proceedings of the 29th ACM International Conference on
  Architectural Support for Programming Languages and Operating Systems
  (ASPLOS)}, 2024.

\bibitem[{Anthropic}(2025)]{claudeagentsdk}
{Anthropic}.
\newblock {Claude Agent SDK}.
\newblock \url{https://github.com/anthropics/claude-agent-sdk-python}, 2025.

\bibitem[Chen et~al.(2018{\natexlab{a}})Chen, Moreau, Jiang, Zheng, Yan, Shen,
  Cowan, Wang, Hu, Ceze, Guestrin, and Krishnamurthy]{chen2018tvm}
Tianqi Chen, Thierry Moreau, Ziheng Jiang, Lianmin Zheng, Eddie Yan, Haichen
  Shen, Meghan Cowan, Leyuan Wang, Yuwei Hu, Luis Ceze, Carlos Guestrin, and
  Arvind Krishnamurthy.
\newblock {TVM}: An automated end-to-end optimizing compiler for deep learning.
\newblock In \emph{13th USENIX Symposium on Operating Systems Design and
  Implementation (OSDI)}, 2018{\natexlab{a}}.

\bibitem[Chen et~al.(2018{\natexlab{b}})Chen, Zheng, Yan, Jiang, Moreau, Ceze,
  Guestrin, and Krishnamurthy]{chen2018autotvm}
Tianqi Chen, Lianmin Zheng, Eddie Yan, Ziheng Jiang, Thierry Moreau, Luis Ceze,
  Carlos Guestrin, and Arvind Krishnamurthy.
\newblock Learning to optimize tensor programs.
\newblock In \emph{Advances in Neural Information Processing Systems
  (NeurIPS)}, 2018{\natexlab{b}}.

\bibitem[Cheng et~al.(2025)Cheng, Liu, Pan, Li, Wang, Krentsel, Xia, Cemri,
  Park, Yang, Chen, Agrawal, Desai, Xing, Sen, Zaharia, and
  Stoica]{cheng2025barbarians}
Audrey Cheng, Shu Liu, Melissa Pan, Zhifei Li, Bowen Wang, Alex Krentsel, Tian
  Xia, Mert Cemri, Jongseok Park, Shuo Yang, Jeff Chen, Lakshya Agrawal, Aditya
  Desai, Jiarong Xing, Koushik Sen, Matei Zaharia, and Ion Stoica.
\newblock Barbarians at the gate: How {AI} is upending systems research.
\newblock \emph{arXiv preprint arXiv:2510.06189}, 2025.

\bibitem[Cobbe et~al.(2021)Cobbe, Kosaraju, Bavarian, Chen, Jun, Kaiser,
  Plappert, Tworek, Hilton, Nakano, Hesse, and Schulman]{cobbe2021gsm8k}
Karl Cobbe, Vineet Kosaraju, Mohammad Bavarian, Mark Chen, Heewoo Jun, Lukasz
  Kaiser, Matthias Plappert, Jerry Tworek, Jacob Hilton, Reiichiro Nakano,
  Christopher Hesse, and John Schulman.
\newblock Training verifiers to solve math word problems.
\newblock \emph{arXiv preprint arXiv:2110.14168}, 2021.

\bibitem[Cummins et~al.(2023)Cummins, Seeker, Grubisic, Elhoushi, Liang,
  Roziere, Gehring, Gloeckle, Hazelwood, Synnaeve, and
  Leather]{cummins2023llmcompiler}
Chris Cummins, Volker Seeker, Dejan Grubisic, Mostafa Elhoushi, Youwei Liang,
  Baptiste Roziere, Jonas Gehring, Fabian Gloeckle, Kim Hazelwood, Gabriel
  Synnaeve, and Hugh Leather.
\newblock Large language models for compiler optimization.
\newblock \emph{arXiv preprint arXiv:2309.07062}, 2023.

\bibitem[Dao(2024)]{dao2024flashattention2}
Tri Dao.
\newblock {FlashAttention-2}: Faster attention with better parallelism and work
  partitioning.
\newblock In \emph{International Conference on Learning Representations
  (ICLR)}, 2024.

\bibitem[Dao et~al.(2022)Dao, Fu, Ermon, Rudra, and
  R{\'e}]{dao2022flashattention}
Tri Dao, Daniel~Y. Fu, Stefano Ermon, Atri Rudra, and Christopher R{\'e}.
\newblock {FlashAttention}: Fast and memory-efficient exact attention with
  {IO}-awareness.
\newblock In \emph{Advances in Neural Information Processing Systems
  (NeurIPS)}, 2022.

\bibitem[Dong et~al.(2025)Dong, Yang, Liu, Wang, Qi, Tarokh, Rangadurai, and
  Yang]{dong2025stark}
Juncheng Dong, Yang Yang, Tao Liu, Yang Wang, Feng Qi, Vahid Tarokh, Kaushik
  Rangadurai, and Shuang Yang.
\newblock {STARK}: Strategic team of agents for refining kernels.
\newblock \emph{arXiv preprint arXiv:2510.16996}, 2025.

\bibitem[Frantar et~al.(2023)Frantar, Ashkboos, Hoefler, and
  Alistarh]{frantar2023gptq}
Elias Frantar, Saleh Ashkboos, Torsten Hoefler, and Dan Alistarh.
\newblock {GPTQ}: Accurate post-training quantization for generative
  pre-trained transformers.
\newblock In \emph{International Conference on Learning Representations
  (ICLR)}, 2023.

\bibitem[Georges et~al.(2007)Georges, Buytaert, and
  Eeckhout]{georges2007rigorous}
Andy Georges, Dries Buytaert, and Lieven Eeckhout.
\newblock Statistically rigorous {Java} performance evaluation.
\newblock In \emph{Proceedings of the 22nd ACM SIGPLAN Conference on
  Object-Oriented Programming, Systems, Languages and Applications (OOPSLA)},
  2007.

\bibitem[Hendrycks et~al.(2021)Hendrycks, Burns, Basart, Zou, Mazeika, Song,
  and Steinhardt]{hendrycks2021mmlu}
Dan Hendrycks, Collin Burns, Steven Basart, Andy Zou, Mantas Mazeika, Dawn
  Song, and Jacob Steinhardt.
\newblock Measuring massive multitask language understanding.
\newblock In \emph{International Conference on Learning Representations
  (ICLR)}, 2021.

\bibitem[Kalibera and Jones(2013)]{kalibera2013rigorous}
Tomas Kalibera and Richard Jones.
\newblock Rigorous benchmarking in reasonable time.
\newblock In \emph{Proceedings of the 2013 International Symposium on Memory
  Management (ISMM)}, 2013.

\bibitem[Kamahori et~al.(2026)Kamahori, Li, Peter, and
  Kasikci]{kamahori2026vibeserve}
Keisuke Kamahori, Shihang Li, Simon Peter, and Baris Kasikci.
\newblock {VibeServe}: Can {AI} agents build bespoke {LLM} serving systems?
\newblock \emph{arXiv preprint arXiv:2605.06068}, 2026.

\bibitem[Kundu et~al.(2026)Kundu, Stoffelen, Wang, Vrancx, and
  Denoyer]{kundu2026kernelarc}
Joyjit Kundu, Ben Stoffelen, Kaili Wang, Peter Vrancx, and Ludovic Denoyer.
\newblock {KernelArc}: A multi-agent framework for {GPU} kernel optimization.
\newblock \emph{arXiv preprint arXiv:2608.17071}, 2026.

\bibitem[Kwon et~al.(2023)Kwon, Li, Zhuang, Sheng, Zheng, Yu, Gonzalez, Zhang,
  and Stoica]{kwon2023vllm}
Woosuk Kwon, Zhuohan Li, Siyuan Zhuang, Ying Sheng, Lianmin Zheng, Cody~Hao Yu,
  Joseph~E. Gonzalez, Hao Zhang, and Ion Stoica.
\newblock Efficient memory management for large language model serving with
  {PagedAttention}.
\newblock In \emph{Proceedings of the 29th Symposium on Operating Systems
  Principles (SOSP)}, 2023.

\bibitem[Leviathan et~al.(2023)Leviathan, Kalman, and
  Matias]{leviathan2023speculative}
Yaniv Leviathan, Matan Kalman, and Yossi Matias.
\newblock Fast inference from transformers via speculative decoding.
\newblock In \emph{International Conference on Machine Learning (ICML)}, 2023.

\bibitem[Lin et~al.(2026)Lin, Modi, Hari, Huang, Ye, Qin, Zhou, Zhang, Wang,
  Damani, Peri, Xie, Kane, Maor, Behar, Cao, Mehta, Singh, Mailthody, Chen, Ye,
  Chen, Chen, Grover, Chen, Liu, Chung, Ceze, Bringmann, Zeller, Lightstone,
  Kozyrakis, and Shi]{solexecbench2026}
Edward Lin, Sahil Modi, Siva Kumar~Sastry Hari, Qijing Huang, Zhifan Ye, Nestor
  Qin, Fengzhe Zhou, Yuan Zhang, Jingquan Wang, Sana Damani, Dheeraj Peri, Ouye
  Xie, Aditya Kane, Moshe Maor, Michael Behar, Triston Cao, Rishabh Mehta,
  Vartika Singh, Vikram~Sharma Mailthody, Terry Chen, Zihao Ye, Hanfeng Chen,
  Tianqi Chen, Vinod Grover, Wei Chen, Wei Liu, Eric Chung, Luis Ceze, Roger
  Bringmann, Cyril Zeller, Michael Lightstone, Christos Kozyrakis, and Humphrey
  Shi.
\newblock {SOL-ExecBench}: Speed-of-light benchmarking for real-world {GPU}
  kernels against hardware limits, 2026.
\newblock URL \url{https://arxiv.org/abs/2603.19173}.

\bibitem[Lin et~al.(2024)Lin, Tang, Tang, Yang, Chen, Wang, Xiao, Dang, Gan,
  and Han]{lin2024awq}
Ji~Lin, Jiaming Tang, Haotian Tang, Shang Yang, Wei-Ming Chen, Wei-Chen Wang,
  Guangxuan Xiao, Xingyu Dang, Chuang Gan, and Song Han.
\newblock {AWQ}: Activation-aware weight quantization for on-device {LLM}
  compression and acceleration.
\newblock In \emph{Proceedings of Machine Learning and Systems (MLSys)}, 2024.

\bibitem[Mankowitz et~al.(2023)Mankowitz, Michi, Zhernov, Gelmi, Selvi,
  Paduraru, Leurent, Iqbal, Lespiau, Ahern, et~al.]{mankowitz2023alphadev}
Daniel~J. Mankowitz, Andrea Michi, Anton Zhernov, Marco Gelmi, Marco Selvi,
  Cosmin Paduraru, Edouard Leurent, Shariq Iqbal, Jean-Baptiste Lespiau, Alex
  Ahern, et~al.
\newblock Faster sorting algorithms discovered using deep reinforcement
  learning.
\newblock \emph{Nature}, 618:\penalty0 257--263, 2023.

\bibitem[Micikevicius et~al.(2022)Micikevicius, Stosic, Burgess, Cornea, Dubey,
  Grisenthwaite, Ha, Heinecke, Judd, Kamalu, Mellempudi, Oberman, Shoeybi, Siu,
  and Wu]{micikevicius2022fp8}
Paulius Micikevicius, Dusan Stosic, Neil Burgess, Marius Cornea, Pradeep Dubey,
  Richard Grisenthwaite, Sangwon Ha, Alexander Heinecke, Patrick Judd, John
  Kamalu, Naveen Mellempudi, Stuart Oberman, Mohammad Shoeybi, Michael Siu, and
  Hao Wu.
\newblock {FP8} formats for deep learning.
\newblock \emph{arXiv preprint arXiv:2209.05433}, 2022.

\bibitem[Mytkowicz et~al.(2009)Mytkowicz, Diwan, Hauswirth, and
  Sweeney]{mytkowicz2009wrongdata}
Todd Mytkowicz, Amer Diwan, Matthias Hauswirth, and Peter~F. Sweeney.
\newblock Producing wrong data without doing anything obviously wrong!
\newblock In \emph{Proceedings of the 14th International Conference on
  Architectural Support for Programming Languages and Operating Systems
  (ASPLOS)}, 2009.

\bibitem[Nangia et~al.(2026)Nangia, Mishra, Gokrani, and
  Chopra]{nangia2026isobench}
Ayush Nangia, Shikhar Mishra, Aman Gokrani, and Paras Chopra.
\newblock {ISO-Bench}: Can coding agents optimize real-world inference
  workloads?
\newblock \emph{arXiv preprint arXiv:2602.19594}, 2026.

\bibitem[Novikov et~al.(2025)Novikov, V{\~u}, Eisenberger, Dupont, Huang,
  Wagner, Shirobokov, Kozlovskii, Ruiz, Mehrabian, Kumar, See, Chaudhuri,
  Holland, Davies, Nowozin, Kohli, and Balog]{novikov2025alphaevolve}
Alexander Novikov, Ng{\^a}n V{\~u}, Marvin Eisenberger, Emilien Dupont, Po-Sen
  Huang, Adam~Zsolt Wagner, Sergey Shirobokov, Borislav Kozlovskii, Francisco
  J.~R. Ruiz, Abbas Mehrabian, M.~Pawan Kumar, Abigail See, Swarat Chaudhuri,
  George Holland, Alex Davies, Sebastian Nowozin, Pushmeet Kohli, and Matej
  Balog.
\newblock {AlphaEvolve}: A coding agent for scientific and algorithmic
  discovery.
\newblock \emph{arXiv preprint arXiv:2506.13131}, 2025.

\bibitem[Ouyang et~al.(2025)Ouyang, Guo, Arora, Zhang, Hu, R{\'e}, and
  Mirhoseini]{ouyang2025kernelbench}
Anne Ouyang, Simon Guo, Simran Arora, Alex~L. Zhang, William Hu, Christopher
  R{\'e}, and Azalia Mirhoseini.
\newblock {KernelBench}: Can {LLMs} write efficient {GPU} kernels?
\newblock \emph{arXiv preprint arXiv:2502.10517}, 2025.

\bibitem[Qin et~al.(2026)Qin, Wan, Han, Zeng, Dai, Wang, and
  Kang]{qin2026enginetailor}
Haiyan Qin, Rui Wan, Jinchen Han, Shulin Zeng, Guohao Dai, Yu~Wang, and Wang
  Kang.
\newblock {EngineTailor}: Minimal complete inference engines for agent-driven
  optimization.
\newblock In \emph{Proceedings of the Eighth International Conference on
  Distributed Artificial Intelligence (DAI)}, 2026.
\newblock arXiv:2611.37129.

\bibitem[Qu et~al.(2026)Qu, Wang, Chen, Li, Liu, Li, Wang, Wen, Fan, Yan, Chen,
  Wang, and Dumoulin]{qu2026compoundingkernel}
Qian Qu, Hongyang Wang, Wenbo Chen, Yichuan Li, Jingguo Liu, Xian Li, Xuan
  Wang, Ruochen Wen, Leo Fan, Yiming Yan, Yutong Chen, Zheshen Wang, and Benoit
  Dumoulin.
\newblock {CompoundingKernel}: Self-improving from zero to first, 2026.
\newblock URL \url{https://arxiv.org/abs/2611.19230}.

\bibitem[{Qwen Team}(2026)]{qwen35model}
{Qwen Team}.
\newblock {Qwen3.5-4B}.
\newblock \url{https://huggingface.co/Qwen/Qwen3.5-4B}, 2026.
\newblock Model card.

\bibitem[Ragan-Kelley et~al.(2013)Ragan-Kelley, Barnes, Adams, Paris, Durand,
  and Amarasinghe]{ragankelley2013halide}
Jonathan Ragan-Kelley, Connelly Barnes, Andrew Adams, Sylvain Paris, Fr{\'e}do
  Durand, and Saman Amarasinghe.
\newblock Halide: A language and compiler for optimizing parallelism, locality,
  and recomputation in image processing pipelines.
\newblock In \emph{ACM SIGPLAN Conference on Programming Language Design and
  Implementation (PLDI)}, 2013.

\bibitem[Romera-Paredes et~al.(2024)Romera-Paredes, Barekatain, Novikov, Balog,
  Kumar, Dupont, Ruiz, Ellenberg, Wang, Fawzi, Kohli, and
  Fawzi]{romeraparedes2024funsearch}
Bernardino Romera-Paredes, Mohammadamin Barekatain, Alexander Novikov, Matej
  Balog, M.~Pawan Kumar, Emilien Dupont, Francisco J.~R. Ruiz, Jordan~S.
  Ellenberg, Pengming Wang, Omar Fawzi, Pushmeet Kohli, and Alhussein Fawzi.
\newblock Mathematical discoveries from program search with large language
  models.
\newblock \emph{Nature}, 625:\penalty0 468--475, 2024.

\bibitem[Rouhani et~al.(2023)Rouhani, Zhao, More, Hall, Khodamoradi, Deng,
  Choudhary, Cornea, Dellinger, Denolf, et~al.]{rouhani2023mx}
Bita~Darvish Rouhani, Ritchie Zhao, Ankit More, Mathew Hall, Alireza
  Khodamoradi, Summer Deng, Dhruv Choudhary, Marius Cornea, Eric Dellinger,
  Kristof Denolf, et~al.
\newblock Microscaling data formats for deep learning.
\newblock \emph{arXiv preprint arXiv:2310.10537}, 2023.

\bibitem[Shui et~al.(2026)Shui, Ma, Xu, Wen, and Wang]{shui2026harness}
Yue Shui, Chenyu Ma, Hangfei Xu, Shengzhao Wen, and Yanpeng Wang.
\newblock Harness engineering for {LLM}-driven {GPU} kernel generation.
\newblock \emph{arXiv preprint arXiv:2607.17979}, 2026.

\bibitem[Skalse et~al.(2022)Skalse, Howe, Krasheninnikov, and
  Krueger]{skalse2022rewardhacking}
Joar Skalse, Nikolaus H.~R. Howe, Dmitrii Krasheninnikov, and David Krueger.
\newblock Defining and characterizing reward hacking.
\newblock In \emph{Advances in Neural Information Processing Systems
  (NeurIPS)}, 2022.

\bibitem[Tillet et~al.(2019)Tillet, Kung, and Cox]{tillet2019triton}
Philippe Tillet, H.~T. Kung, and David Cox.
\newblock Triton: An intermediate language and compiler for tiled neural
  network computations.
\newblock In \emph{Proceedings of the 3rd ACM SIGPLAN International Workshop on
  Machine Learning and Programming Languages (MAPL)}, 2019.

\bibitem[Wei et~al.(2025)Wei, Sun, Seenichamy, Song, Ouyang, Mirhoseini, Wang,
  and Aiken]{wei2025astra}
Anjiang Wei, Tianran Sun, Yogesh Seenichamy, Hang Song, Anne Ouyang, Azalia
  Mirhoseini, Ke~Wang, and Alex Aiken.
\newblock {Astra}: A multi-agent system for {GPU} kernel performance
  optimization.
\newblock In \emph{Fourth Workshop on Deep Learning for Code}, 2025.
\newblock arXiv:2509.07506.

\bibitem[Williams et~al.(2009)Williams, Waterman, and
  Patterson]{williams2009roofline}
Samuel Williams, Andrew Waterman, and David Patterson.
\newblock Roofline: An insightful visual performance model for multicore
  architectures.
\newblock \emph{Communications of the ACM}, 52\penalty0 (4):\penalty0 65--76,
  2009.

\bibitem[Yang et~al.(2024)Yang, Jimenez, Wettig, Lieret, Yao, Narasimhan, and
  Press]{yang2024sweagent}
John Yang, Carlos~E. Jimenez, Alexander Wettig, Kilian Lieret, Shunyu Yao,
  Karthik Narasimhan, and Ofir Press.
\newblock {SWE-agent}: Agent-computer interfaces enable automated software
  engineering.
\newblock In \emph{Advances in Neural Information Processing Systems
  (NeurIPS)}, 2024.

\bibitem[Yang et~al.(2025)Yang, Kautz, and Hatamizadeh]{yang2025gateddeltanet}
Songlin Yang, Jan Kautz, and Ali Hatamizadeh.
\newblock Gated delta networks: Improving {Mamba2} with delta rule.
\newblock In \emph{International Conference on Learning Representations
  (ICLR)}, 2025.

\bibitem[Ye et~al.(2025)Ye, Chen, Lai, Lin, Zhang, Wang, Chen, Kasikci, Grover,
  Krishnamurthy, and Ceze]{ye2025flashinfer}
Zihao Ye, Lequn Chen, Ruihang Lai, Wuwei Lin, Yineng Zhang, Stephanie Wang,
  Tianqi Chen, Baris Kasikci, Vinod Grover, Arvind Krishnamurthy, and Luis
  Ceze.
\newblock {FlashInfer}: Efficient and customizable attention engine for {LLM}
  inference serving.
\newblock In \emph{Proceedings of Machine Learning and Systems (MLSys)}, 2025.

\bibitem[Yeon et~al.(2026)Yeon, Rank, and
  Andriushchenko]{yeon2026inferencebench}
Jehyeok Yeon, Ben Rank, and Maksym Andriushchenko.
\newblock {InferenceBench}: A benchmark for open-ended {LLM} inference
  optimization by {AI} agents.
\newblock \emph{arXiv preprint arXiv:2607.20468}, 2026.

\bibitem[Yu et~al.(2022)Yu, Jeong, Kim, Kim, and Chun]{yu2022orca}
Gyeong-In Yu, Joo~Seong Jeong, Geon-Woo Kim, Soojeong Kim, and Byung-Gon Chun.
\newblock Orca: A distributed serving system for {Transformer}-based generative
  models.
\newblock In \emph{16th USENIX Symposium on Operating Systems Design and
  Implementation (OSDI)}, 2022.

\bibitem[Zheng et~al.(2020)Zheng, Jia, Sun, Wu, Yu, Haj-Ali, Wang, Yang, Zhuo,
  Sen, Gonzalez, and Stoica]{zheng2020ansor}
Lianmin Zheng, Chengfan Jia, Minmin Sun, Zhao Wu, Cody~Hao Yu, Ameer Haj-Ali,
  Yida Wang, Jun Yang, Danyang Zhuo, Koushik Sen, Joseph~E. Gonzalez, and Ion
  Stoica.
\newblock Ansor: Generating high-performance tensor programs for deep learning.
\newblock In \emph{14th USENIX Symposium on Operating Systems Design and
  Implementation (OSDI)}, 2020.

\bibitem[Zheng et~al.(2024)Zheng, Yin, Xie, Sun, Huang, Yu, Cao, Kozyrakis,
  Stoica, Gonzalez, Barrett, and Sheng]{zheng2024sglang}
Lianmin Zheng, Liangsheng Yin, Zhiqiang Xie, Chuyue Sun, Jeff Huang, Cody~Hao
  Yu, Shiyi Cao, Christos Kozyrakis, Ion Stoica, Joseph~E. Gonzalez, Clark
  Barrett, and Ying Sheng.
\newblock {SGLang}: Efficient execution of structured language model programs.
\newblock In \emph{Advances in Neural Information Processing Systems
  (NeurIPS)}, 2024.

\end{thebibliography}
